\documentclass{article}

\usepackage{arxiv}

\usepackage[utf8]{inputenc}
\usepackage[T1]{fontenc}
\usepackage{textcomp}
\usepackage{amsmath}
\usepackage{graphicx}
\usepackage{float}
\usepackage{array}
\usepackage{booktabs}
\usepackage{microtype}
\usepackage[font=small,labelfont=bf]{caption}
\usepackage[round,authoryear]{natbib}
\usepackage{authblk}
\usepackage{xcolor}
\usepackage{url}
\usepackage[colorlinks=true,linkcolor=blue!50!black,citecolor=blue!50!black,urlcolor=blue!50!black]{hyperref}
\usepackage{doi}
\title{Automated virtual forest reconstruction from terrestrial lidar for radiative transfer simulation and synthetic data generation}

\author[1]{Wouter A.~J.~Van den Broeck\thanks{Corresponding author (email: \href{mailto:wouter.vandenbroeck@ugent.be}{wouter.vandenbroeck@ugent.be})}}
\author[2]{Jennifer S.~Adams}
\author[3]{Gabriel Castro}
\author[3,4]{Roberto O.~Chávez}
\author[1]{Wout Cherlet}
\author[1]{Zane T.~Cooper}
\author[3]{Ignacio Lopez}
\author[5]{Pietari Mönkkönen}
\author[1]{Niall Origo}
\author[1]{Kim Calders}

\affil[1]{Q-ForestLab, Department of Environment, Ghent University, Coupure Links 653, 9000 Ghent, Belgium}
\affil[2]{Remote Sensing Laboratories, Department of Geography, University of Zurich, Winterthurerstrasse 190, Zurich 8057, Switzerland}
\affil[3]{Laboratorio de Geo-Información y Percepción Remota, Instituto de Geografía, Pontificia Universidad Católica de Valparaíso, Valparaíso, Chile}
\affil[4]{Instituto de Ecología y Biodiversidad, Santiago, Chile}
\affil[5]{Mathematics Research Centre, Faculty of Information Technology and Communication Sciences, Tampere University, Tampere, Finland}

\date{}

\renewcommand{\headeright}{Preprint}
\renewcommand{\undertitle}{Preprint}
\renewcommand{\shorttitle}{}

\hypersetup{
	pdftitle={Automated virtual forest reconstruction from terrestrial lidar for radiative transfer simulation and synthetic data generation},
	pdfauthor={Wouter A. J. Van den Broeck, Jennifer S. Adams, Gabriel Castro, Roberto O. Chávez, Wout Cherlet, Zane T. Cooper, Ignacio Lopez, Pietari Mönkkönen, Niall Origo, Kim Calders},
	pdfkeywords={Virtual forests; terrestrial laser scanning; radiative transfer; synthetic data generation; remote sensing},
}

\begin{document}
\maketitle

\begin{abstract}
Realistic virtual forests combined with 3D radiative transfer (RT) simulation offer a powerful instrument for remote sensing validation, sensitivity analysis, and synthetic data generation. However, detailed reconstruction of virtual forests from terrestrial laser scanning (TLS) data remains labour-intensive. We present a near-automated workflow for reconstructing explicit mesh-based virtual forest replicas from TLS point clouds using open-source tools, combining RayExtract for terrain extraction, individual tree segmentation, and quantitative structure model fitting, with LeafGen for foliage mesh generation. We demonstrate the workflow by reconstructing six 70$\times$70 m leaf-on temperate deciduous forest plots from Patagonia National Park, Chile, and use the virtual forest scenes in two RT experiments: TLS simulation with Helios++ and Sentinel-2 multispectral top-of-atmosphere (TOA) bidirectional reflectance factor (BRF) simulation with Eradiate. Automated tree segmentation substantially reduced reconstruction effort with limited impact on vertical plant area density distributions (relative mean absolute differences on vertical wood and leaf area density profiles of 10.1 \% and 11.8 \%) and Sentinel-2 TOA BRF simulations (\textless{} 1 \% mean difference for all spectral bands). Simulated TLS scans showed strong visual agreement with the real data, and Sentinel-2 simulations captured spectral and inter-plot variation. However, discrepancies of up to $\sim$30 \% were observed for some spectral bands, indicating remaining limitations and uncertainties in scene reconstruction and RT simulation. Finally, we demonstrate how the virtual forests enable the generation of synthetic point clouds and optical imagery of high spatial resolution with known ground truth. This open, scriptable framework provides a scalable basis for improved physically-based forest remote sensing retrieval across sensors and spatial scales.
\end{abstract}


\section{Introduction}

Forests provide essential ecological, climatic, and societal functions, yet practical global monitoring remains challenging due to their spatial heterogeneity, temporal dynamics, and limited accessibility. Remote sensing offers a non-destructive and scalable means to retrieve forest information, including three-dimensional (3D) structure (e.g. canopy height, cover, and complexity), composition (e.g. species and functional diversity), and dynamics (e.g. phenology, stress, and disturbance) \citep{fassnacht2024}. Fundamentally, forest remote sensing relies on observing the interaction between electromagnetic radiation and forest canopies. The measured signal is therefore shaped by both the radiometric properties of canopy elements and their 3D spatial arrangement \citep{ollinger2011}.

Retrieving forest properties from remote sensing observations remains an inherently ill-posed inverse problem. A wide variety of sensors exist, differing in their spectral, spatial and temporal range and resolution, and no single sensor is optimal for all applications \citep{castle2026}. In addition, retrieval algorithms are often based on empirical or statistical relationships calibrated with limited training data \citep{verrelst2019review}. This can result in incongruences among forest maps derived from different sensors, algorithms, or calibration datasets, creating uncertainties for conservation, climate and development policy \citep{iheaturu2026}. A better physical understanding of which forest properties are encoded in remotely sensed signals, and under which conditions they can be reliably retrieved, is therefore essential.

Vegetation radiative transfer (RT) models provide a physics-based framework to address this challenge by simulating the forward process: the propagation and interaction of electromagnetic radiation within a vegetation scene \citep{ross1981}. These models range from leaf-level models such as PROSPECT and one-dimensional canopy models such as PROSAIL and SCOPE, to more complex three-dimensional models that explicitly represent canopy structure \citep{sibiya2025}, and may include atmospheric effects by coupling with atmosphere RT models such as 6S, MODTRAN or libRadtran \citep{vermote1997, berk1998, mayer2005}. Recent advances in computing power, computer graphics, and physically based rendering have enabled increasingly complex 3D RT simulations, as implemented in models such as DART-Lux, LESS, DIRSIG5, and Eradiate \citep{wang2022, qi2019, goodenough2017, leroy2025}. By improving the simulation of the forward process, these models can help constrain and ultimately improve solutions to the inverse problem of retrieving forest properties from remote sensing observations.

The output of RT simulations can strongly depend on the representation of the forest scene. Virtual forests can be represented at different levels of structural detail, ranging from abstract leaf clouds or turbid media i.e. voxels filled with scattering properties, to geometric archetypes, boundary-based representations, and explicit triangular meshes \citep{lanconelli2025, qi2022, zhou2023}. These representations differ in their computational requirements, their ability to preserve structural detail, and their suitability for different applications \citep{ligot2014}. A further distinction can be made between procedurally generated forests, semi-empirical replicas, and detailed empirical replicas of real forests. Procedural models can generate plausible tree or forest architectures without being tied to a specific measured stand, for example using L-systems or functional-structural plant models \citep{weber1995, vos2010, boudon2012, newlands2022, raistrick2023}. Semi-empirical replicas use field inventory such as tree position, diameter, height and species information, to constrain a virtual stand, while individual trees are represented by matching these measurements to generated tree models \citep{stuckens2009, disney2011, schneider2014, cote2018, schafer2023}. However, for validating remote sensing simulations against real observations at high spatial resolution, detailed empirical forest replicas based on measured 3D data are needed.

Laser scanning has become one of the most important sources of data for reconstructing realistic 3D forest scenes. Alternative reconstruction techniques such as structure from motion, Gaussian splatting or neural radiance fields have shown impressive results in other 3D scene domains, but run into their limits for complex fine-detailed outdoor canopy scenes \citep{li2025}. Airborne laser scanning can cover large areas but usually lacks the spatial detail and below-canopy sampling required to reconstruct individual trees explicitly, hence such data are often converted into voxel, ellipsoid, or boundary-based representations \citep{schneider2014, ebengo2021, gao2022, lin2023, zhao2024}. Terrestrial laser scanning (TLS), in contrast, provides highly detailed point clouds of forest structure and is increasingly used in forest research \citep{maeda2025}. However, transforming TLS point clouds into radiative-transfer-ready virtual forests requires several processing steps, including point cloud segmentation, reconstruction of woody and foliage structure, and assignment of radiometric properties.

A critical step in this workflow is the segmentation of forest point clouds into meaningful semantic and instance components. Manual segmentation remains a common baseline but is impractical for larger datasets. Multiple automated approaches have therefore been proposed. Semantic segmentation typically classifies the forest into ground, wood and foliage points and can be performed using theory-driven approaches, such as with laser return intensity thresholds or geometric rules \citep{chen2025, tian2022}, or more recent data-driven approaches \citep{vandenbroeck2025}. Tree instance segmentation is arguably an even more important bottleneck as many reconstruction algorithms operate at the level of individual trees. Similarly, automated methods include theory driven approaches such as RayExtract and Treeiso \citep{lowe2021raycloudtools, xi2022}, and data-driven approaches such as TreeLearn and ForestFormer3D \citep{henrich2024, xiang2025}.

Once segmented, forests can be reconstructed for RT simulation using voxel-based, boundary-based, or explicit surface-based approaches. Voxelization has the advantage of requiring fewer processing steps when individual trees do not have to be identified and can be computationally efficient \citep{liu2022}. However, a major drawback of voxel-based RT is that results depend on voxel size \citep{liu2022}. Additionally, estimating voxel plant area density, plant angle distribution, and clumping from TLS remains challenging due to occlusion, beam divergence, multiple returns, and sampling limitations \citep{lowe2021canopy, soma2021, nguyen2022, xing2024}. Boundary-based and ellipsoid-based approaches can improve computational efficiency while preserving relevant canopy shape information \citep{qi2022}. Explicit surface reconstruction, combining woody quantitative structure models (QSMs) with generated foliage meshes, offers the highest level of geometric realism and provides direct access to surface-based ground truth quantities, but is demanding to automate.

Multiple QSM algorithms have been developed to fit geometric primitives, most often cylinders, to the woody part of tree point clouds, including TreeQSM \citep{raumonen2013}, AdTree \citep{du2019}, AdQSM \citep{fan2020}, TreeGraph \citep{yang2024}, RayExtract \citep{devereux2026} and the data-driven TreeStructor \citep{zhou2025}. These algorithms differ in their flexibility and structural assumptions of representing diverse tree shapes, robustness to noisy point clouds, requirement for prior leaf-wood segmentation, computational efficiency and ease of use \citep{cooperinreview}. On the other hand, tools for explicit foliage generation based on TLS point clouds or QSMs are less represented. Some approaches have been described, but are either closed-source or lack in flexibility or documentation \citep{bohnreckziegel2021, janoutova2019, janoutova2021, cote2011}. Recently, \citet{monkkonen2025} proposed LeafGen, an extension of the FaNNI software \citep{akerblom2018}, as an effort to address this gap, allowing foliage generation based on flexible leaf shapes and parametric distributions for leaf area density, orientation and size.

Several previous studies have demonstrated the potential of detailed TLS-based forest reconstruction for RT modelling, either with the voxel-based approach \citep{beland2025, beland2024, kukenbrink2021, kesselring2024} or the explicit surface approach \citep{cote2009, calders2018, janoutova2021, liu2023, malenovsky2023, liu2024, gan2024, hanousek2025}. These studies have shown the value of virtual forest replicas for comparing simulated and observed remote sensing products including hemispherical photographs, airborne or satellite multi-/hyperspectral images and airborne laser scans. However, the reconstruction workflows often require substantial manual effort, limiting their scalability and the number of available fully reconstructed scenes. To date, the 1 ha Wytham Woods scene remains the only explicit virtual forest replica included in the radiative transfer model intercomparison (RAMI) exercise \citep{lanconelli2025}.

This lack of scalable, documented, and open workflows is a major barrier to the broader use of virtual forests in RT studies. Although large volumes of TLS data are increasingly available, for example on platforms such as 3Dtrees.earth \citep{gerberding2026}, only a limited number of detailed reconstructed forest scenes exist. A particular bottleneck is individual tree segmentation, where manual intervention can dominate the total reconstruction time. Automated tree segmentation methods could substantially reduce this workload, but their influence on downstream RT simulations remains insufficiently studied. In addition, while several studies have compared simulations from detailed forest replicas with airborne multi- or hyperspectral observations, fewer studies have simulated and evaluated high-spatial-resolution spaceborne observations, especially top-of-atmosphere (TOA) quantities. This is partly because coupling complex atmospheric RT with explicit 3D forest scenes remains challenging, even though atmospheric effects are essential when realistically simulating passive optical remote sensing products \citep{doxani2023}.

At the same time, the combination of 3D virtual forests and physically-based RT models offers an underexploited opportunity for generating synthetic data, particularly at spatial resolutions higher than those achievable with simpler canopy representations. Because explicit virtual forests contain known structural and spectral properties, they can be used to generate physically realistic high-resolution remote sensing observations with complete ground truth labels. Such synthetic datasets can support method validation, sensitivity analysis, sensor design, and the training of machine learning models for inverse 3D RT retrievals. Recent studies have begun to explore this latter potential, for example by training deep learning models on simulated plant images, laser scanning point clouds, or satellite imagery for tasks such as semantic segmentation, species classification, leaf area index (LAI) inversion, canopy cover estimation, and tree crown delineation \citep{jin2021, lei2024, esmoris2024, chaity2024, jiang2024, jin2024}. However, the generation of such datasets from realistic TLS-derived forest replicas remains limited by the effort required to reconstruct the virtual scenes.

In this study, we present a near-automated workflow for reconstructing virtual forest replicas from TLS point clouds using state-of-the-art open-source tools. Based on prior benchmarking studies \citep{cherlet2026}, the workflow combines RayExtract for terrain extraction, individual tree segmentation, and QSM fitting with LeafGen for the generation of leaf meshes. We apply the workflow to six forest plots in Patagonia National Park, Chile, and use the resulting mesh-based virtual forests as input for RT simulations. To evaluate the impact of automated tree segmentation, we compare reconstructions based on automated and manual tree segmentation for one plot and assess their influence on both simulated TLS point clouds and simulated Sentinel-2 MSI TOA bidirectional reflectance factors (BRF). We further compare simulations with real TLS and Sentinel-2 observations and demonstrate how the reconstructed virtual forests can be used to generate labelled synthetic remote sensing data.

In sum, this study makes four main contributions. First, it provides a documented, scriptable, and largely automated workflow for reconstructing mesh-based virtual forests from TLS data using open-source tools. Second, it quantifies the effect of automated versus manual tree instance segmentation on the resulting mesh reconstruction and downstream RT simulations. Third, it demonstrates the use of detailed TLS-derived forest replicas for simulating both active laser scanning and passive satellite optical observations. Finally, it illustrates how virtual forest RT workflows can support physically-based synthetic remote sensing data generation for algorithm development, method validation, sensitivity analysis, and future sensor design.

\section{Methods}

\subsection{Data}

To demonstrate our workflow for automated virtual forest reconstruction, we use data from a field campaign conducted in Patagonia National Park (Chile) in January 2025 (southern hemisphere summer). During this campaign, TLS and field spectrometry data were collected. The study site and data modalities are described in more detail below.

\subsubsection{Study site}

\begin{figure}[htb!]
	\centering
	\includegraphics[width=\textwidth]{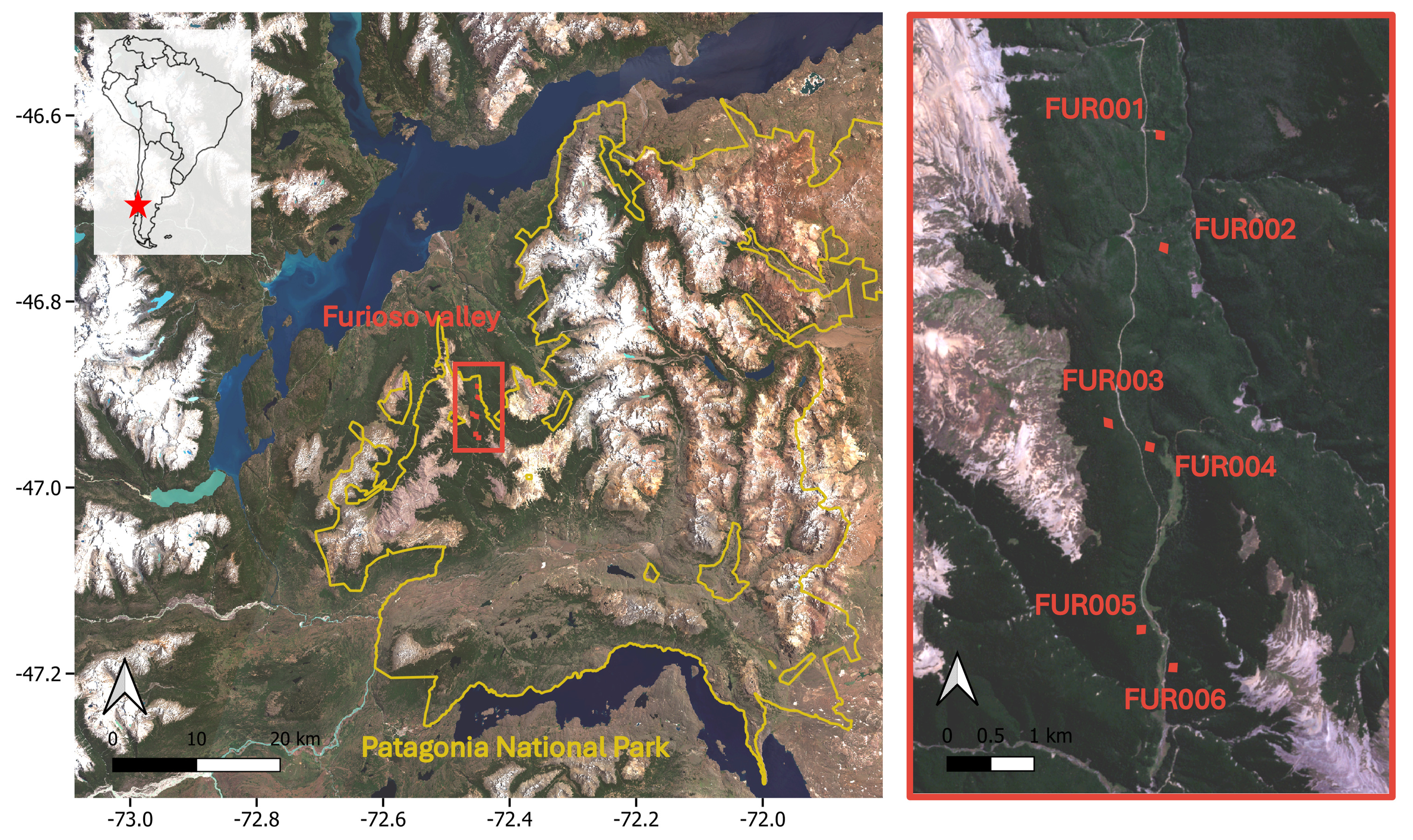}
	\caption{Study site with indication of the six forest plots located in the Furioso valley in Patagonia National Park, Chile. The background image is a cloud free true-color composite Sentinel-2 L2A mosaic from January 2025.}
	\label{fig:sites}
\end{figure}

\begin{figure}[htb!]
	\centering
	\includegraphics[width=0.57\textwidth]{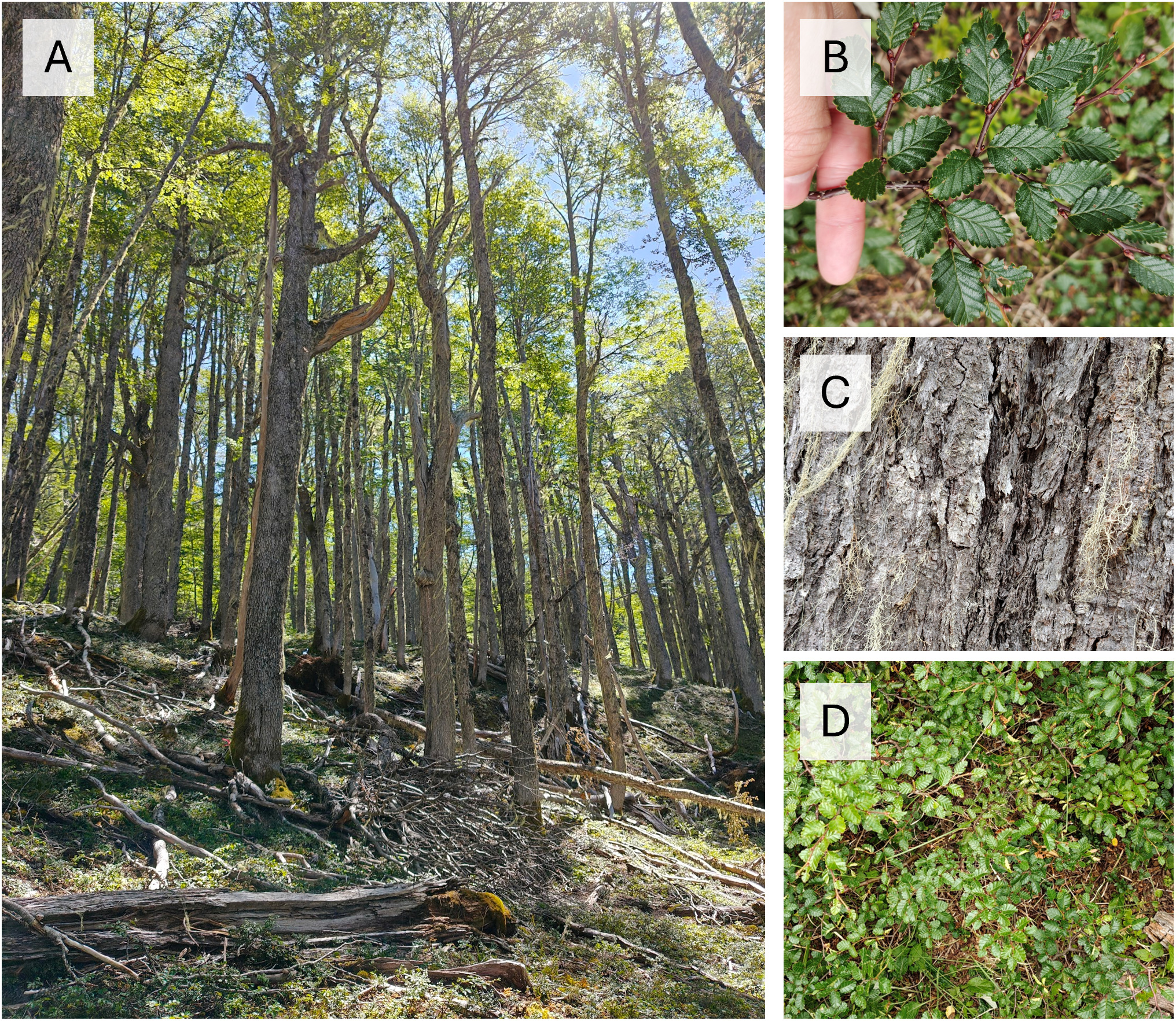}
	\caption{Pictures of the study site. A: lenga beech (\emph{Nothofagus pumilio}) forest, B: lenga leaves, C: lenga bark, D: understory.}
	\label{fig:pictures}
\end{figure}

The study site is the Furioso valley located in Patagonia National Park, Southern Chile (Fig.~\ref{fig:sites}). The greater area is sparsely populated and characterized by a mountainous landscape (90 -- 2400 m a.s.l.) covered with large lakes, glaciers, pastures, and native lenga forests. Lenga forests are named for the dominant tree species present, the deciduous lenga beech (\emph{Nothofagus pumilio)} (Fig.~\ref{fig:pictures}). Lenga beech trees have dark green, elliptic, toothed, 2-4 cm long leaves, with an approximate growing season from October to April, and can tolerate both frost and heavy snow loads in winter, and droughts in summer \citep{barrera2000}. The tree species can exhibit a diverse morphology depending on the elevation and exposure, reaching maximum heights in the valley of roughly 25 m, with often a substantial number of dead or broken branches, and branches covered with lichen. The understory is mainly composed of lenga beech saplings, grass or leaflitter patches, and frequently a significant amount of downed woody debris. The main disturbance agents are small-scale windstorms and local timber, and more recently a concerning increase in large-scale defoliations caused by caterpillars of the native moth \emph{Ormiscodes amphimone} \citep{estay2019, chavez2019, soto2022, estay2023}. Along the valley, six plot locations were selected (plot code FUR-X with North to South numbering; Fig.~\ref{fig:sites}), with lenga beech being the only occurring tree species in all plots.

\subsubsection{Terrestrial laser scanning}

\begin{figure}[htb!]
	\centering
	\includegraphics[width=0.87\textwidth]{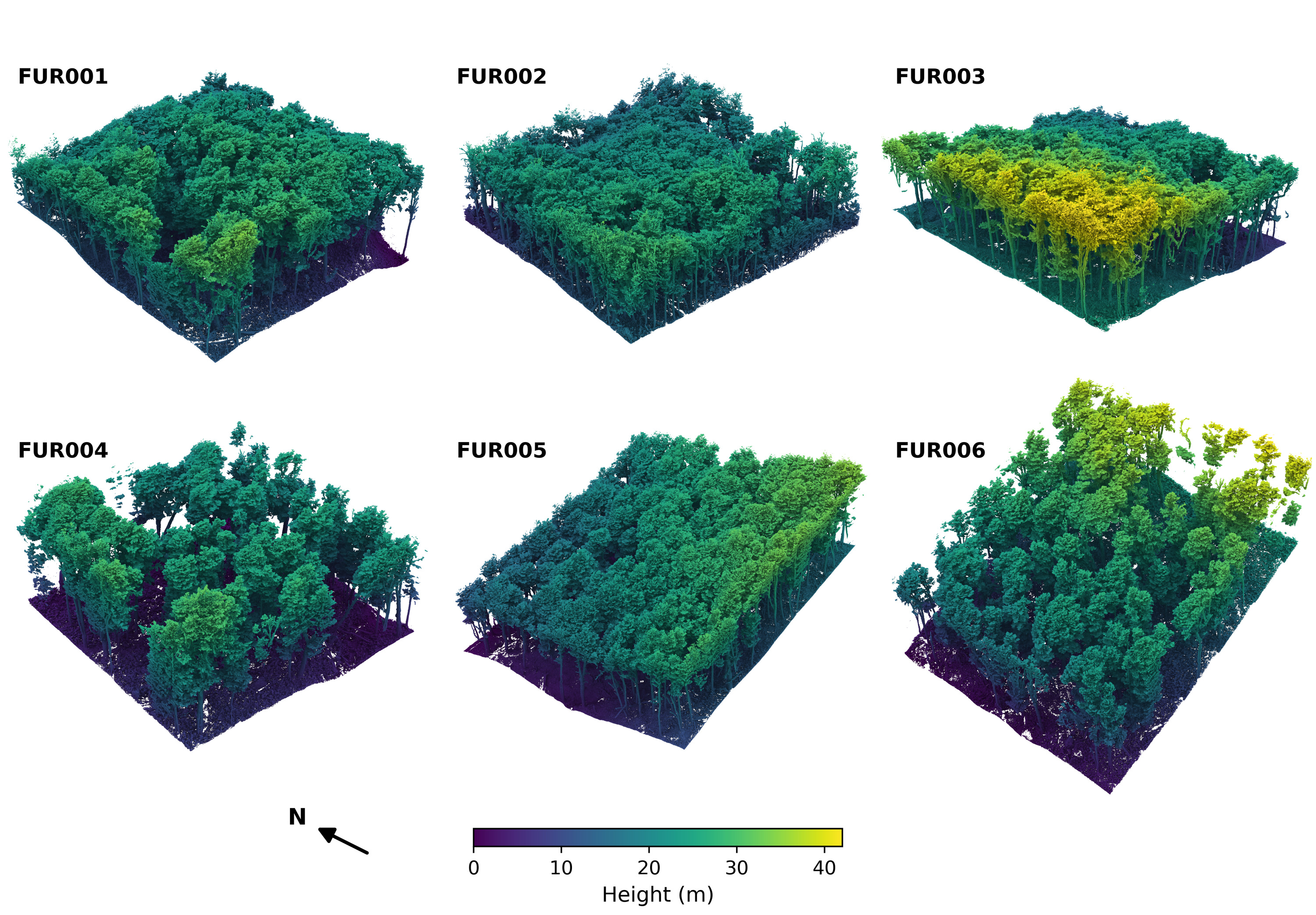}
	\caption{Oblique view of the forest plot point clouds of the six sites, looking at their approximate southwest corners (coloured by height above lowest point).}
	\label{fig:plots}
\end{figure}

At the six locations, TLS data was collected covering a 50$\times$50 m approximately cardinally oriented area. The plots were scanned using a RIEGL-VZ400i multiple return laser scanner (wavelength = 1550 nm, beam divergence = 0.35 mrad) mounted on a surveying tripod on a 6$\times$6 grid with a 10 m spacing, following the recommendations in \citet{wilkes2017}. At each position an upright (zenith = 30$^{\circ}$ -- 130$^{\circ}$, azimuth = 0$^{\circ}$ -- 360$^{\circ}$) and 90$^{\circ}$ tilted scan were made using a pulse frequency of 1200 kHz and angular resolution of 0.03$^{\circ}$, following the observations in \citet{verhelst2024}. TLS data collection was carried out in near windless conditions, but minor wind effects were observed in some scans. A total of 72 scans per plot were filtered (-20 dB \textless{} reflectance \textless{} 5dB, deviation \textless{} 20 dB) and co-registered within the Riscan-Pro (v. 2.22.1) software using onboard IMU and RTK corrected GNSS positioning, automatic plane matching and multi-station adjustment with manual quality control (see \citet{calders2017}, and \url{https://github.com/qforestlab/riscan_registration} for the detailed workflow). Subsequently, the plot point clouds were downsampled by keeping the average point within each 1 cm voxel, clipped to 70$\times$70 m (50$\times$50 m plot + 10 m buffer on each side), filtered on isolated points (search radius = 0.15 m, minimum number of points = 2) and exported in global coordinates (EPSG:32718). To facilitate subsequent data processing steps, the square plot point clouds were rotated to be axis aligned and translated to have the left-bottom point as the origin (0, 0), while keeping track of the affine spatial transformation matrices. Fig.~\ref{fig:plots} shows the resulting six forest plot point clouds. Table~\ref{tab:plots} and Fig.~\ref{fig:distributions} provide an overview and summary statistics.

\begin{table}[htb!]
	\centering
	\caption{Overview and summary statistics for the six forest plots. The slope and aspect were calculated from the best plane fit through the four plot corner points. The mean diameter at breast height (DBH), mean tree height, mean crown radius and stem density were derived using RayExtract applied to the 50$\times$50 m forest plot point clouds, including only living trees (based on visual assessment) with DBH threshold \textgreater{} 2 cm. The canopy cover was calculated from the plot mesh reconstruction, using top-down intersection sampling.}
	\label{tab:plots}
	\footnotesize
	\setlength{\tabcolsep}{3pt}
	\begin{tabular}{l>{\centering\arraybackslash}m{3.2cm}>{\centering\arraybackslash}m{1.5cm}>{\centering\arraybackslash}m{1.3cm}>{\centering\arraybackslash}m{1.1cm}>{\centering\arraybackslash}m{1.2cm}>{\centering\arraybackslash}m{1.3cm}>{\centering\arraybackslash}m{1.4cm}>{\centering\arraybackslash}m{1.5cm}}
	\toprule
	Plot name & Coordinates (lon; lat) [$^{\circ}$] & Altitude [m a.s.l.] & Slope [$^{\circ}$] (aspect) & DBH avg. [cm] & Height avg. [m] & Crown radius avg. [m] & Stem density [ha\textsuperscript{-1}] & Canopy cover \textgreater2m [\%] \\
	\midrule
	FUR001 & -72.47168; -46.87911 & 739 & 13 (E) & 24 & 15 & 4.7 & 848 & 69 \\
	FUR002 & -72.47058; -46.89074 & 805 & 12 (NE) & 16 & 11 & 3.3 & 2196 & 81 \\
	FUR003 & -72.47811; -46.90909 & 1035 & 22 (E) & 27 & 17 & 5.1 & 836 & 81 \\
	FUR004 & -72.47173; -46.91142 & 930 & 7 (NE) & 43 & 22 & 6.6 & 268 & 58 \\
	FUR005 & -72.47213; -46.93037 & 983 & 15 (NE) & 29 & 16 & 4.9 & 672 & 78 \\
	FUR006 & -72.46714; -46.93418 & 939 & 23 (W) & 31 & 16 & 5.3 & 492 & 63 \\
	\bottomrule
	\end{tabular}
\end{table}

\subsubsection{Field spectroscopy}

\begin{figure}[htb!]
	\centering
	\includegraphics[width=0.8\textwidth]{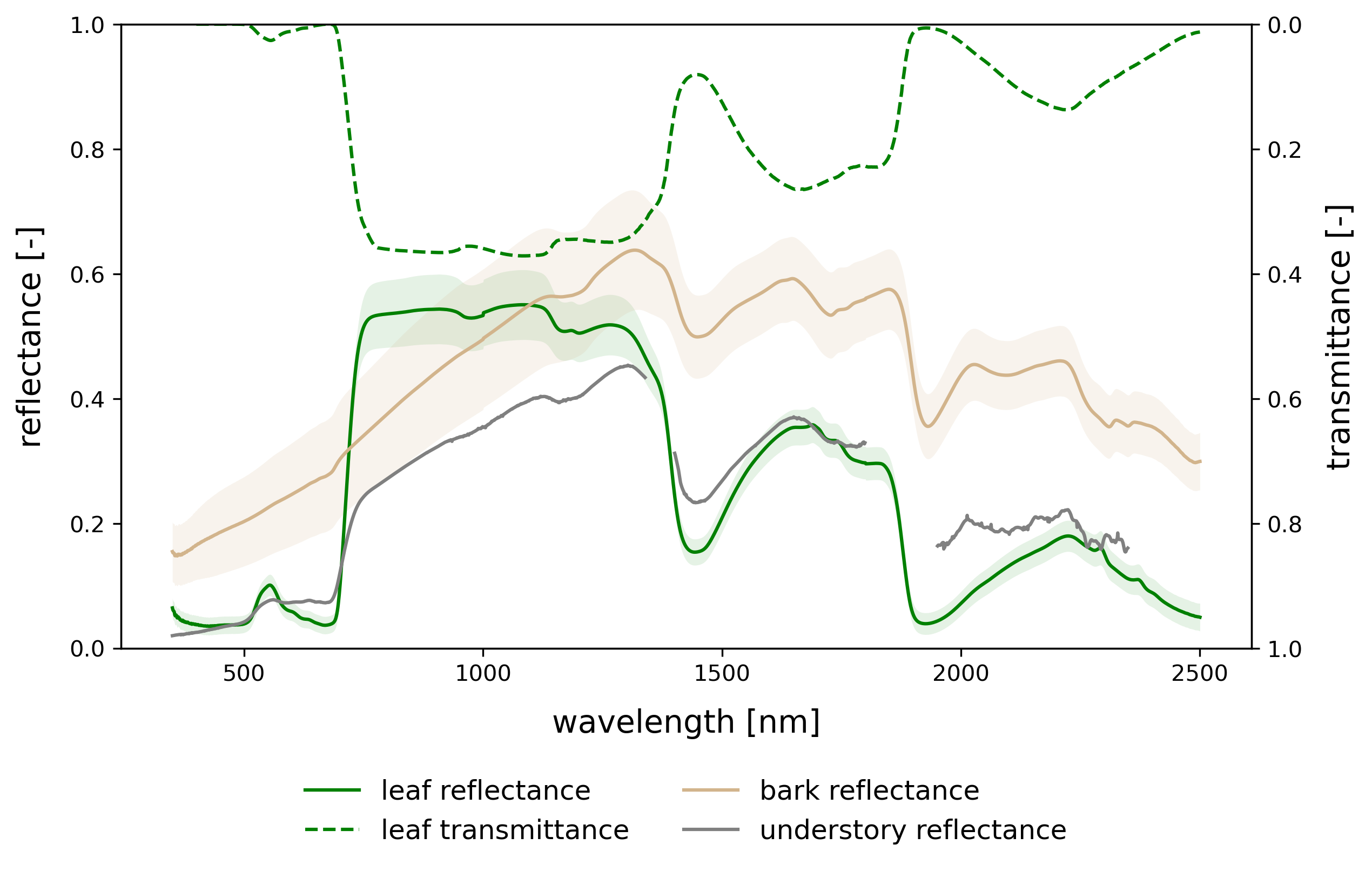}
	\caption{Measured conical-conical reflectance spectra for leaves and bark as a mean ($\pm$ std) over all samples and plots, and hemispherical-conical reflectance spectrum for a representative understory measurement (FUR002). The leaf transmittance is calculated from the average reflectance using the inverted Prospect-d model.}
	\label{fig:spectra}
\end{figure}

Within the six plots, reflectance spectra were collected with an ASD FieldSpec 4 Hi-Res spectroradiometer (350 -- 2500 nm) with fiber optic cable (25$^{\circ}$ field of view) of the understory, and leaves and bark of the lenga trees (Fig.~\ref{fig:spectra}). At each plot, three trees were selected: one near the SW corner, one near the center of the plot, and one near the NE corner. Leaf sampling was conducted by using a big shot slingshot system to acquire two top-of-canopy branches, from which three leaves per branch were selected, giving a total of 18 leaf measurements per plot. For the bark, 4 measurements were made for each of the selected trees. Only limited understory measurements were conducted due to time and weather constraints. Some understory spectra were collected at plot FUR004, with two measurements at all internal scan locations (32 in total) and additional samples targeting specific surface cover types: two for each of downed wood, understory lenga beech saplings/shrubs, understory sedges and herbs, and bare soil. Unstable and cloudy atmospheric conditions caused low signal-to-noise-ratio (SNR) readings. Two more random understory measurements with higher SNR were taken at FUR002. All measurements were taken around midday (11 am -- 3 pm, UTC -3).

For the leaves, conical-conical reflectance factors (CCRF) were measured using an ASD Plant Probe with Leaf Clip. For the bark, CCRFs were measured by holding the ASD Plant Probe against the bark at breast height. For the understory, hemispherical-conical reflectance factors (HCRF) were measured by holding a leveled pistol grip at waist height. Each measurement consisted of taking a white reference measurement (with leaf clip white puck for leaves, white reference cap for bark, or 5$\times$5 inch calibrated Spectralon panel for understory) before and after the actual sample measurement. All raw white reference and sample measurements were converted from native format (.asd) to text files (.txt) using the Viewspec Pro software. The reflectance factors were adjusted by dividing by the white reference reflectance (mean value of the measurement taken before and after).

\subsection{Virtual forest reconstruction} \label{sec:reconstruction}

\begin{figure}[htb!]
	\centering
	\includegraphics[width=0.95\textwidth]{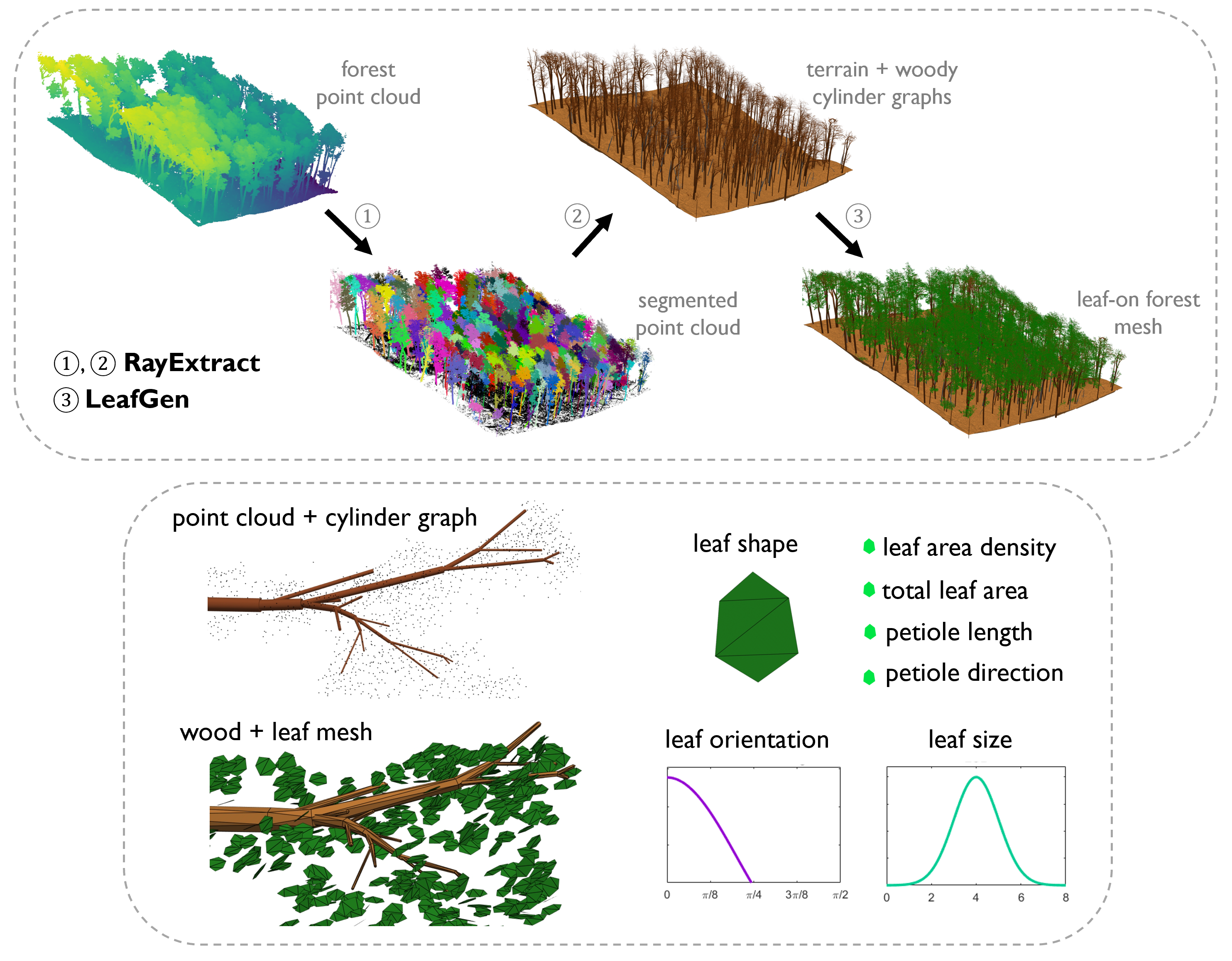}
	\caption{Workflow for mesh reconstruction from a forest point cloud. The top panel shows the different processing steps, using the RayExtract and LeafGen tools. The bottom panel shows a zoom on the cylinder graph (=QSM) fitting and resulting triangular wood and leaf meshes (left), and the input variables for LeafGen (right).}
	\label{fig:workflow}
\end{figure}

Our proposed near-automated virtual forest reconstruction workflow from TLS consists of the following steps (Fig.~\ref{fig:workflow}): (1) tree instance segmentation, (2) terrain mesh and QSM fitting, and (3) leaf generation. For the first two steps we use the RayCloudTools and Treetools software (section~\ref{sec:raycloudtools}), for the last step we use the LeafGen software (section~\ref{sec:leafgen}).

We demonstrate the workflow by reconstructing virtual forest replicas for the six Furioso plots. We selected and manually segmented all trees in one plot (FUR006) as a reference to investigate the influence of the automated tree instance segmentation step on downstream RT simulations. All trees having full or partial coverage within this 50$\times$50 m plot were manually segmented using Riscan Pro, and visually classified as being alive or dead (i.e. leafless). Manual tree segmentation took approximately 2 weeks full time by a single operator.

\subsubsection{RayCloudTools} \label{sec:raycloudtools}

The RayCloudTools and the corresponding Treetools software are a suite of open-source command line tools with associated C++ library \citep{lowe2021raycloudtools}. A subset of RayCloudTools, grouped under the name RayExtract, is dedicated to the automated processing of forest point clouds, as described in \citet{devereux2026}. We use RayExtract for (1) terrain mesh extraction, (2) individual tree instance segmentation, and (3) tree cylinder graph fitting, where one of the strengths of the method lies in that it effectively combines step (2) and (3). We use RayExtract because it is currently state-of-the-art for tree instance segmentation while being computationally efficient \citep{cherlet2026}, and the resulting tree cylinder graphs have been volumetrically cross-validated against destructively harvested trees and other commonly used QSM algorithms \citep{cooperinreview}. Additionally, it does not require prior leaf-wood segmentation.

The RayExtract method starts with extracting a triangular terrain mesh, using the sand model method to generate the highest lower bound of the forest plot point cloud based on a conical kernel with a certain gradient \citep{lowe2022}. Next, it uses this terrain mesh to identify tree bases and simultaneously build up a Dijkstra's shortest path graph from the tree bases to all points in the forest, discouraging cross-connection to neighboring branches and preferring smooth paths. These paths are then clustered and split into individual stems, guided by morphological self-similarity and Leonardo's rule to aid branch radius and taper calculations \citep{devereux2026}.

\begin{figure}[htb!]
	\centering
	\includegraphics[width=\textwidth]{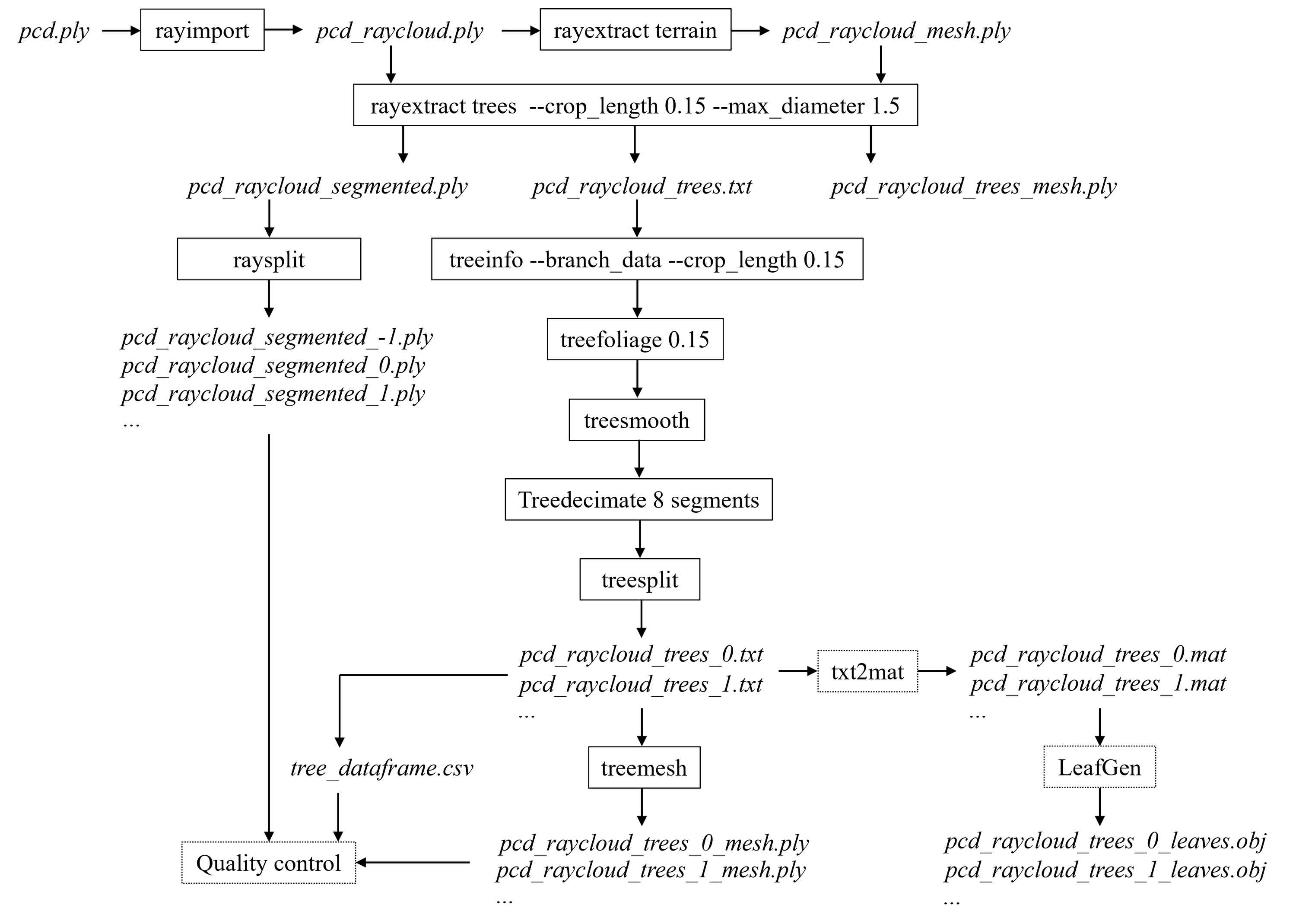}
	\caption{Virtual forest reconstruction workflow using RayExtract and LeafGen, starting from a forest plot point cloud (\emph{pcd.ply}). Full line boxes indicate RayExtract commands.}
	\label{fig:flowchart}
\end{figure}

Our detailed RayExtract workflow is given in Fig.~\ref{fig:flowchart}. For terrain mesh extraction we used default parameter values (gradient = 1). For combined tree extraction and QSM reconstruction we used default parameter values, except for the \emph{max\_diameter}, which we increased to 1.5 (default = 0.9 m), and the \emph{crop\_length}, which we decreased to 0.15 (default = 1 m). The \emph{crop\_length} determines the distance from the end points to which small branches are cropped, consequently `shrinking' the QSM if set at a higher value. We did not use the minimum parameter value to prevent creating an unnecessarily high number of tiny branches fitted on the sparse outer region of the tree point cloud. To further reduce the file size of the resulting QSMs -- relevant for downstream RT simulation -- we applied smoothing and decimation. We also used the \emph{treefoliage} algorithm as a rudimentary approach to identify leafless branches to inform the leaf generation step (section~\ref{sec:leafgen}). The algorithm calculates a foliage surface density budget per branch cylinder based on point cloud density within a set distance threshold from the branch.

The resulting segmented point cloud and corresponding forest QSM were split into individual files for each tree and the individual tree QSMs were converted to triangular meshes for later use in RTM software. All tree QSMs were then subjected to quality control by visually overlaying the point clouds with their corresponding mesh and classifying the tree as either \emph{tree} (tree with leaves), \emph{snag} (tree without leaves), \emph{understory} (noisy or small point cloud representing some vegetation with leaves, but which should not be considered for tree statistics), \emph{fix} (mesh is missing or does not fit the point cloud well: the QSM needs to be refitted), or \emph{reject} (useless point cloud). QSMs for the \emph{fix} trees (roughly \textless{} 5\% of all trees) were regenerated by re-running the RayExtract workflow on the single tree point clouds with either a different parameter set (mostly changing the terrain \emph{gradient}, or tree extraction \emph{distance\_limit} or \emph{girth\_height\_ratio}) or, as last recourse, with a manually cleaned version of the point cloud. Lastly, the remainder of the segmented point cloud, i.e., all non-tree points after applying the RayExtract workflow, was inspected to confirm that no trees were missed.

We applied the above workflow to all six Furioso plots. The trees in the buffer (outer 10 m) were not subjected to visual assessment, but assumed to all have leaves. The same workflow was also applied to derive QSMs for the manually segmented trees of plot FUR006 and its buffer.

\subsubsection{LeafGen} \label{sec:leafgen}

LeafGen is an open-source Matlab package, which generates leaves as non-intersecting triangular meshes given an individual tree point cloud or QSM and user defined leaf distributions \citep{monkkonen2025}. The main input variables and distributions are the leaf shape, leaf area density (LAD), leaf orientation (LO), leaf size (LS), total leaf area, and petiole length and direction (Fig.~\ref{fig:workflow}).

Since LeafGen expects the QSM to be a matlab file (.mat), we first converted all RayExtract QSMs from its native format (.txt) to the LeafGen format using a custom python script. During conversion, we linearly extended the outer cylinders with 0.1 m, to account for the \emph{crop\_length} in the RayExtract step. The rationale for using 0.1 m is that the leaves of the considered tree species (lenga beech) have an approximate maximal length of 0.05 m, such that branch extension plus leaf size equals the crop length (0.1 + 0.05 = 0.15). Then, a leaf triangular mesh file was generated for all QSMs classified as \emph{tree} or \emph{understory}. The total (one-sided) leaf area for each tree was calculated by distributing the total leaf area of the plot over all trees using the total tree branch lengths relative to the total plot branch length as weights. Branches with a mean foliage surface density budget (calculated from the \emph{treefoliage} algorithm, see section~\ref{sec:raycloudtools}) below an arbitrary threshold of 3 were `disabled' and not populated with leaves. The total leaf area in the plot was calculated by multiplying the plot size (e.g. 70$\times$70 m in our case) with the LAI. Because no direct field measurements of LAI were available, LAI was set to 3 m\textsuperscript{2} m\textsuperscript{-2}, based on literature estimates derived from measured total leaf mass and specific leaf area in lenga forest plots \citep{barrera2000, hertel2008, gutierrez1991}.

The leaf and petiole distributions were set as given in Table~\ref{tab:leafgen}, loosely based on visual observations at the field site. The leaf shape consists of four triangles (Fig.~\ref{fig:workflow}), to mimic the leaf shape of lenga beech (Fig.~\ref{fig:pictures}B). For the LAD distribution the \emph{qsm} option was used, which distributes the leaves among branches in proportion to their lengths, and concentrates the leaf positions within each branch towards the tips. Since RayExtract constructs more branches in dense canopy regions of the point cloud (i.e., more foliated), using the \emph{qsm} option for LAD will assign more leaf area to those regions. The LO distribution was chosen to be predominantly planophile. Following \citet{pisek2013}, a planophile or a plagiophile LO distribution is a more appropriate assumption than a spherical one for RT modelling in temperate broadleaf forests in the absence of field measurements.

\begin{table}[htb!]
	\centering
	\caption{LeafGen parameters. See \citet{monkkonen2025} for more information.}
	\label{tab:leafgen}
	\small
	\begin{tabular}{ll}
	\toprule
	Property & Value / distribution \\
	\midrule
	LAI & 3 \\
	LADD (h, d, c) & qsm \\
	LOD inc & dewit (a=3, b=2.5) \\
	LOD az & uniform \\
	LSD & normal (m=0.0004, v=0.0001\textsuperscript{2}) \\
	petioleDirDist & ${\sin{(\theta)}}^{8}$ \\
	petioleLengthLim & [0.01, 0.06] \\
	\bottomrule
	\end{tabular}
\end{table}

\subsection{Radiative transfer simulation}

\begin{figure}[htb!]
	\centering
	\includegraphics[width=0.82\textwidth]{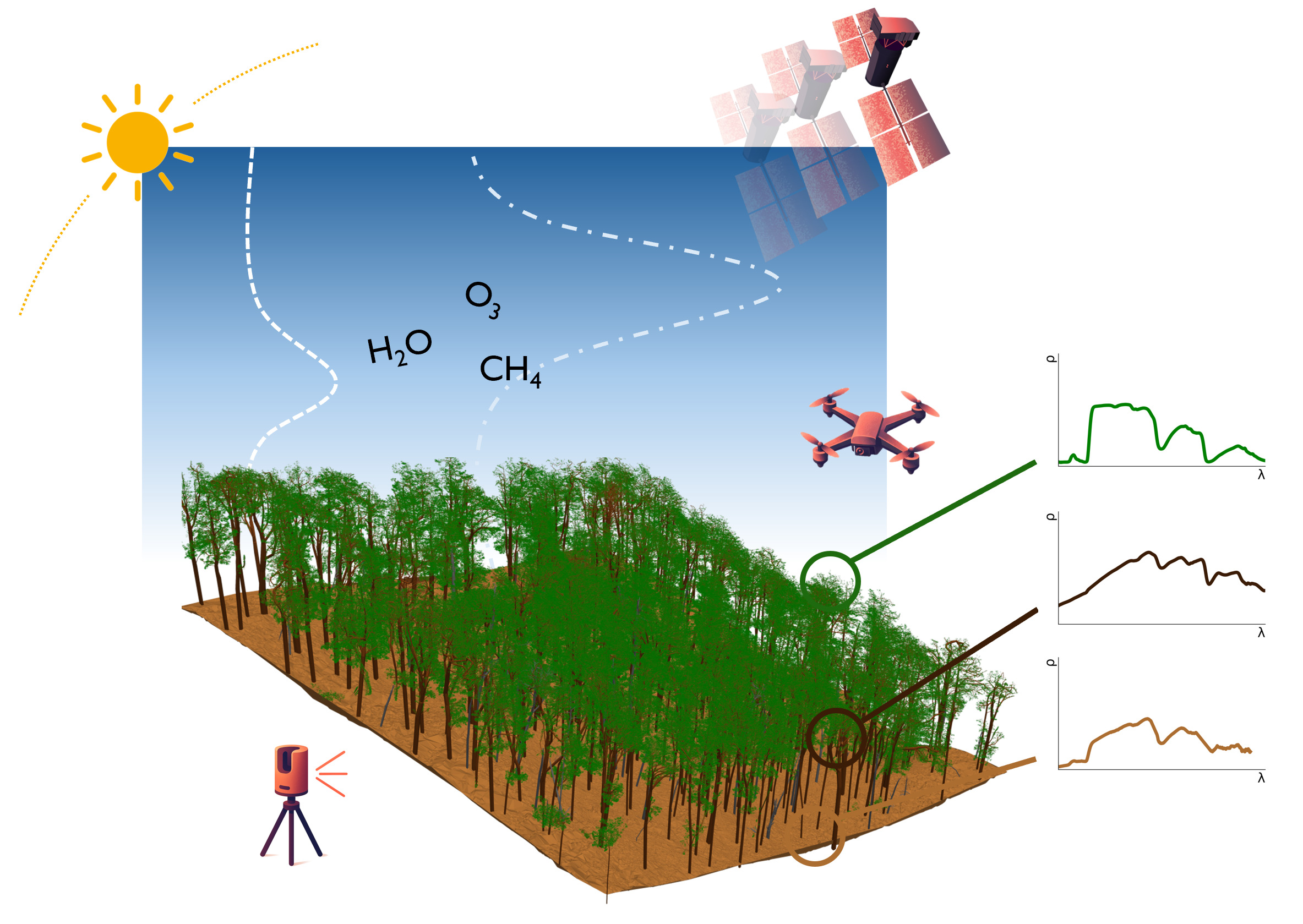}
	\caption{Schematic representation of the radiative transfer simulation environment: a virtual forest replica as 3D triangular mesh combined with surface reflectance spectra ($\lambda$ = wavelength, $\rho$ = reflectance) of its components (leaf, bark, understory) is used to simulate remote sensing products such as lidar, drone or satellite imaging.}
	\label{fig:rtscheme}
\end{figure}

Fig.~\ref{fig:rtscheme} schematically represents the RT simulation environment: a 3D triangular mesh replica of the forest is combined with (measured) reflectance spectra of the different components (surface, bark, leaf) and optionally an atmosphere to virtually simulate any active or passive sensor acquisitions in the optical domain. We demonstrate the use of virtual forest replicas for RT simulation and physically realistic data generation with two case studies: (1) virtual laser scanning, and (2) satellite passive optical imaging.

\subsubsection{Virtual laser scanning}

As a first approach to validate our virtual forest reconstruction workflow, we re-simulated real TLS scans. To do so, we used the open-source \emph{Helios++} (v2.1.0) advanced lidar simulator \citep{winiwarter2022}. The same settings were used for the virtual scanner as for the real scanner, i.e. a RIEGL VZ400i with 0.03$^{\circ}$ beam angular resolution. All terrain, wood and leaf meshes were converted to OBJ format with a linked material file as required by the software. The material reflectance at the laser wavelength (1550 nm) was taken from the measured spectra (Fig.~\ref{fig:spectra}). The exact scanner position (X, Y, Z) and orientation (roll, pitch, yaw) were retrieved from the real scanner orientation parameters. For fair comparison between the simulated and real scans, the real scans were clipped to the extent of the forest mesh. Simulations were run on a desktop with 26-core Intel(R) Xeon(R) w7-2595X with 385 GB RAM running Ubuntu 22.04, and required close to all RAM capacity.

\subsubsection{Satellite passive optical imaging}

As a second validation approach, we used the six reconstructed Furioso plots to simulate acquisitions from the multi-spectral imager (MSI) onboard the Copernicus Sentinel 2 (S2) satellites. S2-MSI imagery is among the most widely used multispectral Earth observation products given its global coverage at high spatial (10 -- 60 m) and temporal (2 -- 5 days) resolution while being freely available and accompanied by detailed processing documentation. Specifically, we simulated the level-1C (L1C) product, which is the ortho-rectified and geolocated (UTM/WGS84) top of atmosphere (TOA) bidirectional reflectance factor (BRF):

\begin{equation} \label{eq:brf}
	{BRF}_{k} = \frac{\pi L_{k}}{U \cdot E_{k}\cos\theta_{s}}
\end{equation}

with ${BRF}_{k}$ [-] the TOA BRF for spectral band \emph{k} and certain sun-viewing geometry ($\theta_{s},\ \varphi_{s},\ \theta_{v},\ \varphi_{v}$), \emph{U} a sun-earth distance scaling factor, $L_{k}$ [W.m\textsuperscript{-2}.nm\textsuperscript{-1}.sr\textsuperscript{-1}] the radiance for band \emph{k}, $E_{k}$ [W.m\textsuperscript{-2}.nm\textsuperscript{-1}] the solar irradiance for band \emph{k}, and $\theta_{s}$ the sun zenith angle.

We downloaded the S2B-MSI L1C granule acquired on the 9\textsuperscript{th} of January 2025 (14:27 UTC) from the Copernicus Data Space Ecosystem, as it aligned closest in time to the field campaign while having the least cloud cover over the Furioso valley. The digital numbers were converted to BRF by adding the offset and multiplying with the quantification value provided in the metadata. For each of the six plots, a 2$\times$2 pixel window of 40$\times$40 m with ground sampling distance (GSD) of 20 m was retrieved around the plot centers. The spectral bands 2, 3, 4 and 8 were bilinearly interpolated from its native 10 m to 20 m GSD. Bands 1, 9 and 10 were not considered.

To simulate the TOA BRF, we used the open-source \emph{Eradiate} (v1.0.2) 3D RT software \citep{leroy2025}, selected for its high accuracy, efficiency and easy integration into scientific workflows as a python package. Additionally, it offers a state-of-the-art (1D) atmospheric model and is validated against various RT benchmarks \citep{lanconelli2025}. Eradiate solves the RT equation by using backwards Monte-Carlo ray tracing performing a random walk from the sensor to an emitter, based on a modified Mitsuba 3 radiometric kernel.

The considered simulation parameters are given in Table~\ref{tab:eradiate}. The 3D scene input are the six 70$\times$70 m near-automated reconstructed triangular mesh forest replicas and the one replica reconstructed from manual tree segmentation. The forest meshes were centered around the origin and rotated to their correct cardinal orientation. The corresponding reflectance spectra are the measured bark and leaf CCRF and understory HCRF (Fig.~\ref{fig:spectra}), assuming a Lambertian bi-directional reflectance distribution function (BRDF). The leaf transmittance was calculated by running least square optimization on the PROSPECT-d model to best match the measured reflectance values (range 400 -- 2500 nm), using the python packages \emph{scipy} (v1.10.0) and \emph{prosail} (v2.0.5), and then using the model to derive estimated transmittance.

For each of the plots, we also used a Copernicus background digital elevation model (DEM) with an extent of 60$\times$60 km centered on the plot and 30 m GSD, converted to a triangular mesh using Delaunay triangulation (Fig.~\ref{fig:dem}). The BRDF of the DEM was assumed to be Lambertian with the reflectance spectrum calculated as the average of the S2-L2A cloud free composite of January 2025, interpolated to the central band wavelengths (Fig.~\ref{fig:dem}, inset). Both the DEM and S2-L2A composite were downloaded using the \emph{sentinelhub} python package (v3.11.1). The background DEM was moved up/down such that its maximum height within the plot extent equaled the minimum height of the plot terrain mesh.

The atmosphere was assumed heterogeneous with a molecular and particle component. For the molecular component, the AFGL 1986 US standard thermophysical profile and Panellus molecular absorption database were used. Scaling factors for the standard profile for ozone, water vapour and methane were calculated using data retrieved from the global reanalysis (EAC4) product from the Copernicus Atmospheric Monitoring service (CAMS) using the \emph{cdsapi} python package (Fig.~\ref{fig:atmosphere}). The data retrieved were the surface pressure and total column mass of the molecules for the 9\textsuperscript{th} of January 2025 at 15:00 UTC averaged over the area between -46.5$^{\circ}$ and -47.5$^{\circ}$ latitude and -73.0$^{\circ}$ and -72.0$^{\circ}$ longitude, which were further converted to molar fractions and subsequent scaling factors (Appendix~\ref{app:scaling}). The particle layer was assumed to be a uniform layer of 1 km height positioned above the plot with the total column aerosol optical depth (AOD) at 550 nm similarly retrieved from CAMS.

The sun-sensor geometry was obtained from the metadata accompanying the downloaded data granule. For simplicity, we used the average solar and viewing angles over the tile. The TOA BRF for bands B2 -- B8, B8a, B11 and B12 for the six plots was simulated using the multipixel distant measure with a 2$\times$2 pixel target rectangle of 40$\times$40 m at 25 m above the highest point of the terrain mesh centered on the forest mesh. The spectral response functions were also retrieved from the metadata. Simulations were performed using the correlated k distribution (CKD) mode, with 10,000 samples per pixel (SPP). The same desktop computer was used as for the virtual laser scanning, but simulations only consumed roughly 50 GB RAM.

\begin{figure}[htb!]
	\centering
	\includegraphics[width=0.57\textwidth]{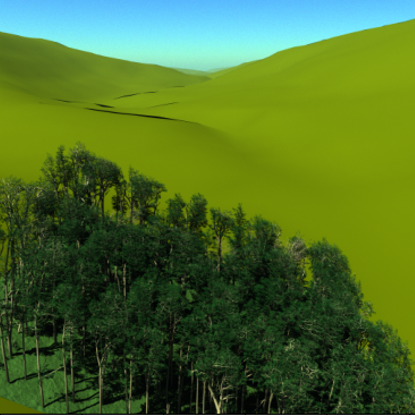}
	\caption{Simulated pinhole camera (50$^{\circ}$ f.o.v.) high resolution RGB image (440 nm, 550 nm, 660 nm) of the FUR006 virtual forest scene placed on a background DEM with CAMS atmosphere.}
	\label{fig:pinhole}
\end{figure}

To illustrate the complete setup, Fig.~\ref{fig:pinhole} shows a simulated pinhole camera RGB image of one of the virtual forests placed on the background DEM and with CAMS atmosphere.

\begin{table}[htb!]
	\centering
	\caption{Eradiate simulation parameters.}
	\label{tab:eradiate}
	\small
	\begin{tabular}{ll}
	\toprule
	Property & Value \\
	\midrule
	\emph{Scene} & \\
	\quad elements & triangular meshes \\
	\quad BRDF & Lambertian \\
	\addlinespace
	\emph{Atmosphere} & \\
	\quad absorption data & panellus \\
	\quad particle data & 6S continental \\
	\quad thermoprops & afgl 1986 US standard \\
	\quad AOD (550 nm) & 0.0627 \\
	\quad O\textsubscript{3} scale factor & 0.214 \\
	\quad H\textsubscript{2}O scale factor & 5.18 \\
	\quad CH\textsubscript{4} scale factor & 1.17 \\
	\addlinespace
	\emph{Illumination} & \\
	\quad type & sun disk \\
	\quad irradiance data & Coddington 2021 1nm \\
	\addlinespace
	\emph{Sun-sensor geometry} & \\
	\quad sun zenith ($\theta$\textsubscript{s}) & 36.4$^{\circ}$ \\
	\quad sun azimuth\textsuperscript{*} ($\varphi$\textsubscript{s}) & 59.1$^{\circ}$ \\
	\quad sensor zenith ($\theta$\textsubscript{v}) & 2.8$^{\circ}$ \\
	\quad sensor azimuth\textsuperscript{*} ($\varphi$\textsubscript{v}) & 186.0$^{\circ}$ \\
	\addlinespace
	\emph{Measure} & \\
	\quad type & multi-pixel distant (rectangular target) \\
	\quad SRF & Sentinel 2B MSI (B2 -- B8, B8a, B11, B12) \\
	\bottomrule
	\end{tabular}

	\vspace{4pt}
	\begin{minipage}{0.75\textwidth}\footnotesize
	\textsuperscript{*} Azimuth angles follow a North = 0$^{\circ}$, clockwise increasing convention.\\
	BRDF = bi-directional reflectance distribution function, AOD = aerosol optical depth, SRF = spectral response function
	\end{minipage}
\end{table}

\section{Results}

\subsection{Virtual forest reconstructions}

\begin{figure}[htb!]
	\centering
	\includegraphics[width=0.73\textwidth]{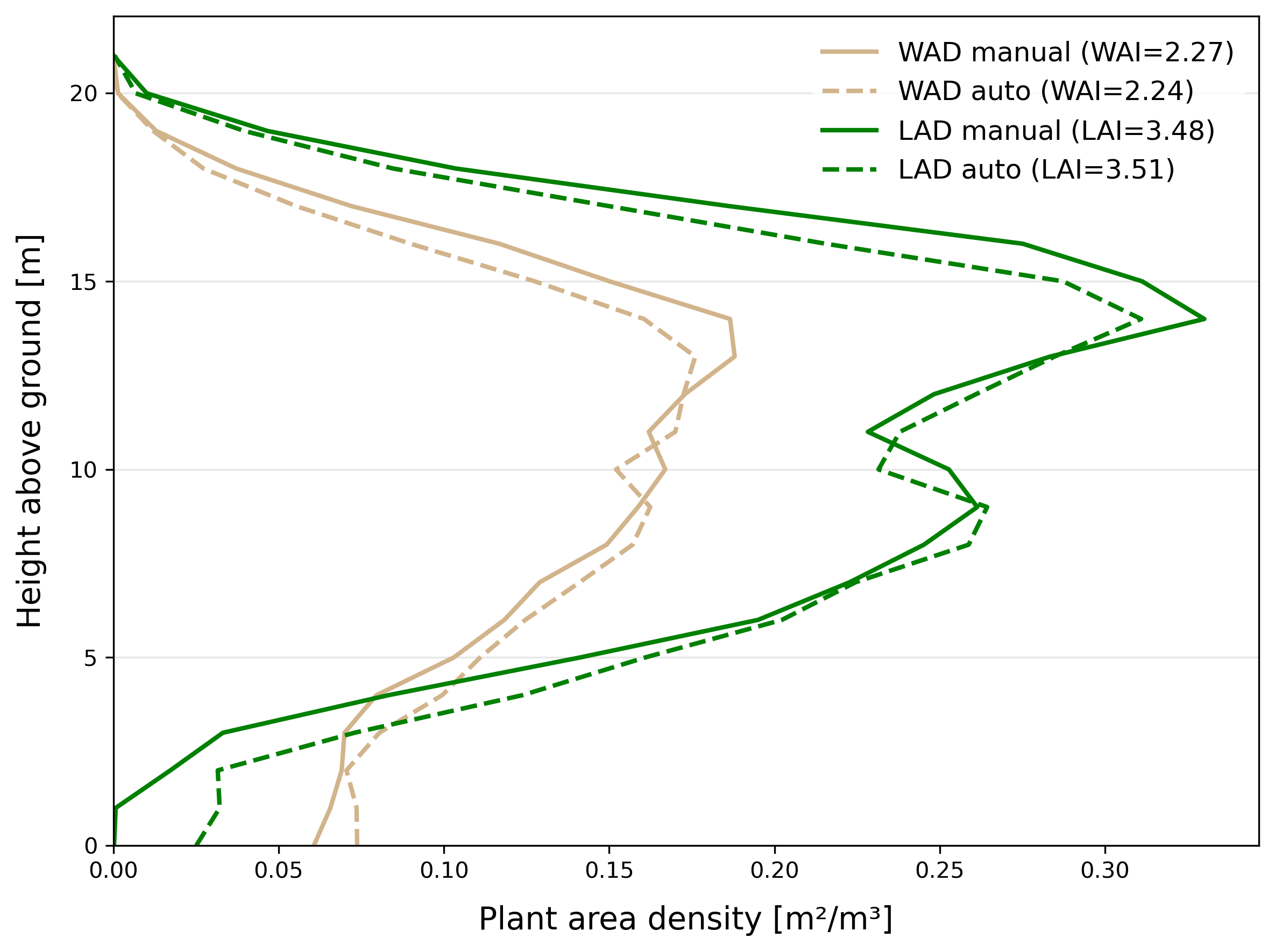}
	\caption{Vertical wood and leaf area density distributions (WAD, LAD) calculated from the 50$\times$50 m FUR006 forest mesh reconstruction using manual versus automated tree instance segmentation using RayExtract (1 m height bins). WAI = wood area index, LAI = leaf area index.}
	\label{fig:profiles}
\end{figure}

Fig.~\ref{fig:profiles} displays the vertical wood area density (WAD [m\textsuperscript{2}/m\textsuperscript{3}]) and leaf area density (LAD [m\textsuperscript{2}/m\textsuperscript{3}]) distributions computed from the 50$\times$50 m FUR006 forest mesh reconstruction (1 m height bins), using either manual tree segmentation or automated tree segmentation using RayExtract. The automated WAD and LAD distributions closely match the manual distributions (relative mean absolute differences of 10.1 \% and 11.8 \%, Pearson correlations of 97.5 \% and 98.0 \%, and bias of 0.0 m\textsuperscript{2}/m\textsuperscript{3} and 0.0 m\textsuperscript{2}/m\textsuperscript{3}, respectively). The wood area index (WAI [m\textsuperscript{2}/m\textsuperscript{2}]), being the integral of the WAD distribution, is nearly identical for both scenarios (2.27 for manual vs 2.24 for automated). A similar result is observed for the total canopy cover fraction (64 \% for manual vs 63 \% for automated). Fig.~\ref{fig:topmanauto} further confirms the similarity. One noticeable difference in the WAD and LAD distributions is the understory (ca. \textless{} 2 m height), stemming from QSMs that were created and kept in noisy point cloud regions when using the automated segmentation, which were not created when using manual segmentation. Since the total targeted leaf area was set as a pre-defined parameter, the LAI for both scenarios is, as expected, near identical (3.48 m\textsuperscript{2}/m\textsuperscript{2} for manual vs 3.51 m\textsuperscript{2}/m\textsuperscript{2} for automated).

\begin{figure}[htb!]
	\centering
	\includegraphics[width=0.85\textwidth]{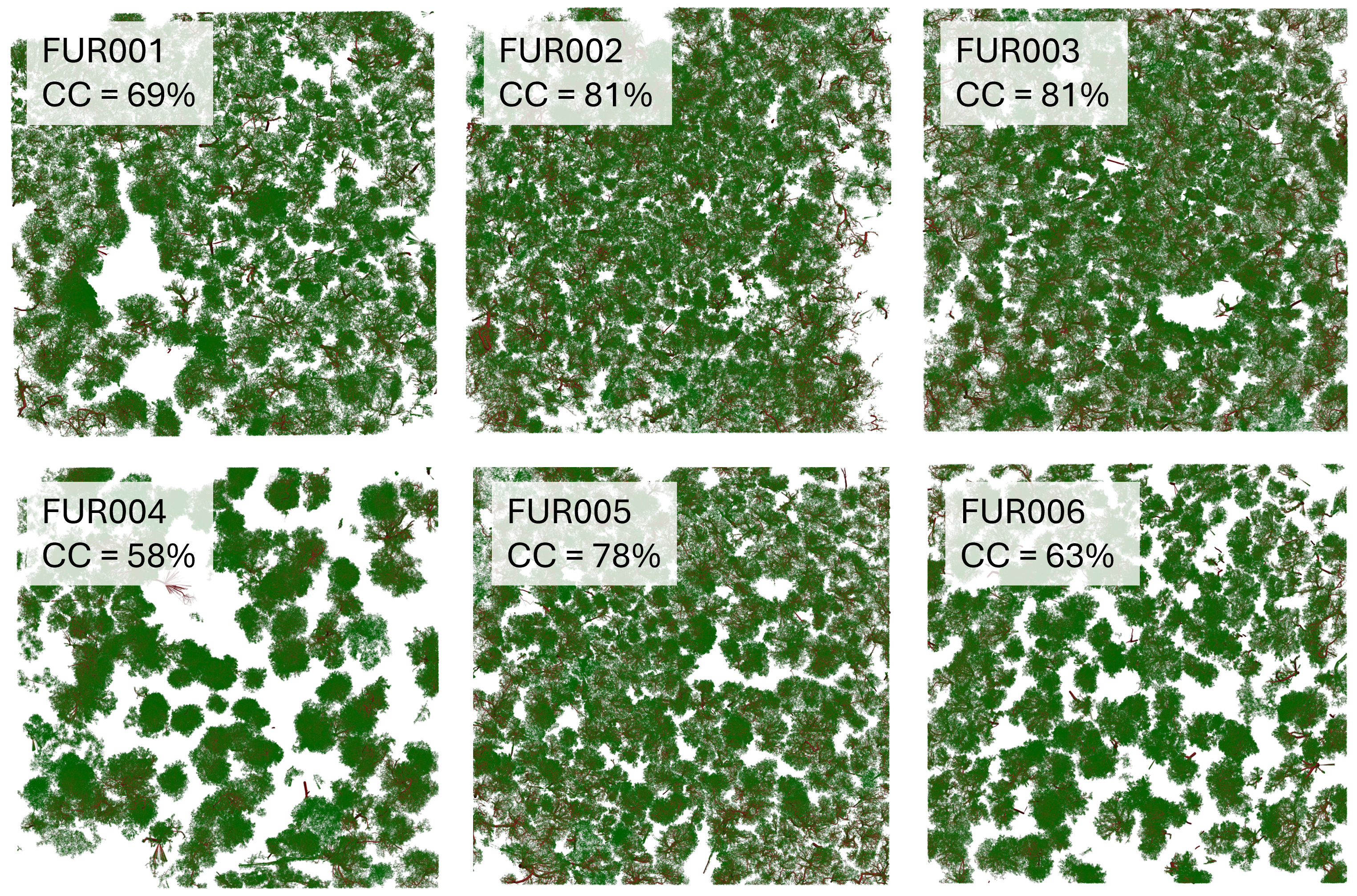}
	\caption{The six 70$\times$70 m reconstructed Furioso plots (using automated tree segmentation) shown as orthogonal top views of the wood (brown) and leaf (green) triangular meshes with indication of canopy cover (CC). The terrain is not shown.}
	\label{fig:topview}
\end{figure}

Fig.~\ref{fig:topview} shows the complete mesh reconstructions for all six 70$\times$70 m Furioso plots using our near-automated workflow. A variety of different canopy cover patterns is clearly visible. Canopy cover values were only minorly affected (\textless5 \%p) when perturbing the LAI with $\pm$1 m\textsuperscript{2}/m\textsuperscript{2} (Fig.~\ref{fig:lai}).

\subsection{TLS simulation}

\begin{figure}[htb!]
	\centering
	\includegraphics[width=\textwidth]{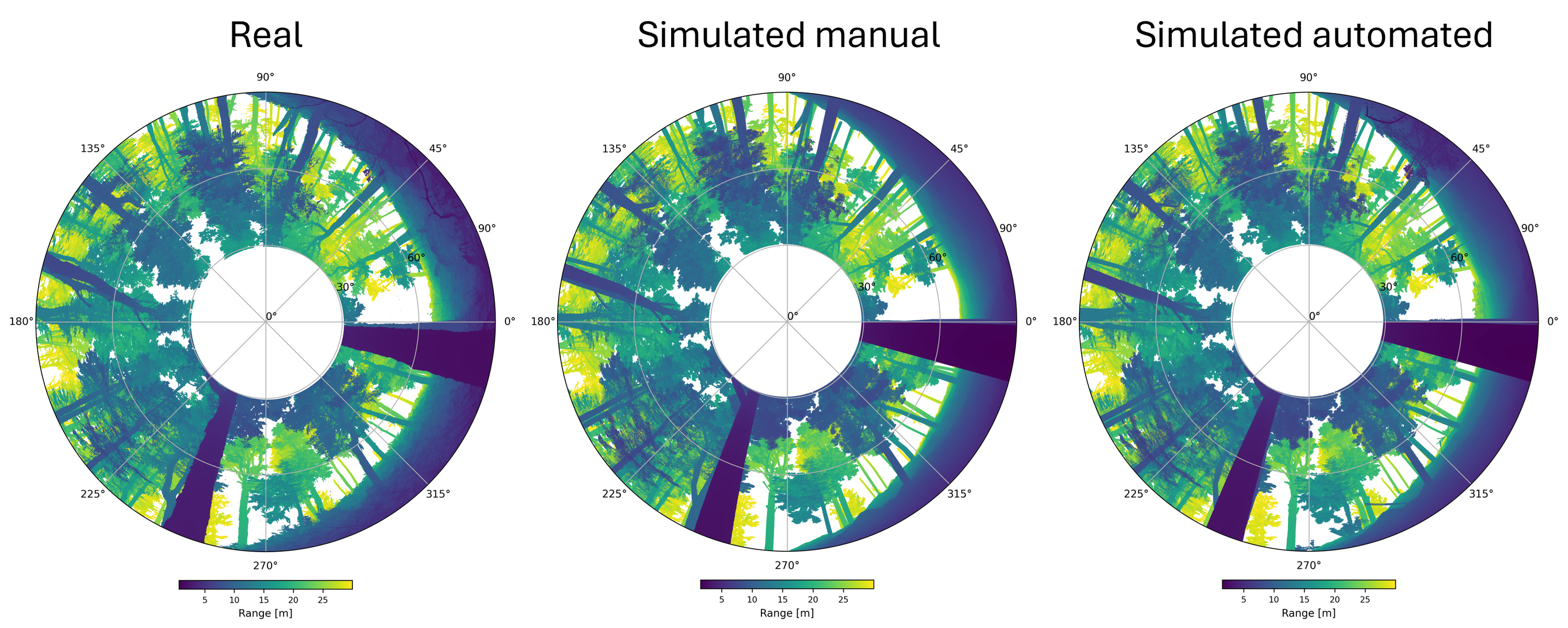}
	\caption{Polar plots showing a centrally located upright real scan within FUR006 compared to simulated scans using either manual or automated tree segmentation. The points are plotted using their azimuth, zenith and range value, with a max range cutoff of 30 m.}
	\label{fig:tlssim}
\end{figure}

Fig.~\ref{fig:tlssim} compares a real upright TLS scan at a central position within plot FUR006 with simulated scans of the mesh reconstructed forest using either manual or automated tree segmentation. The simulation visually closely matches the real scan. As expected, the tree stems and terrain appear smoother in the simulation as the tree QSMs were smoothed and the terrain modelled as a relatively smooth mesh. Some more understory is visible in the simulated scan using the automated reconstruction, as also remarked in the previous section.

\subsection{Sentinel 2 MSI simulation}

\begin{figure}[htb!]
	\centering
	\includegraphics[width=0.72\textwidth]{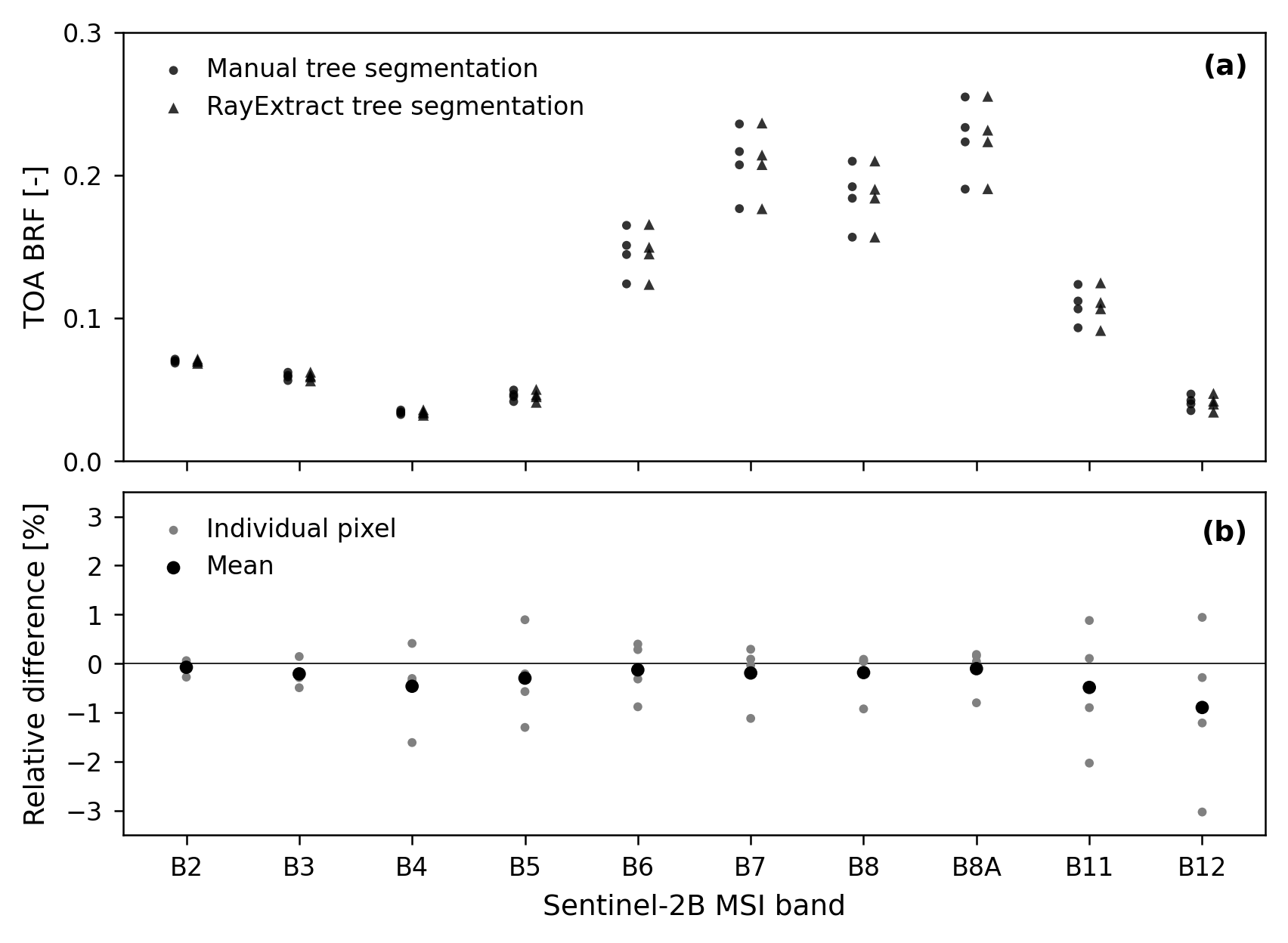}
	\caption{(a) Simulated Sentinel-2B MSI top of atmosphere (TOA) bidirectional reflectance factor (BRF) for multiple spectral bands when using the forest mesh reconstructed from manual or automated tree segmentation. The data points represent four 20$\times$20 m pixels covering FUR006. (b) The inset shows the relative difference, calculated as \emph{(automated -- manual) / manual}.}
	\label{fig:manvsauto}
\end{figure}

As for the TLS simulation, the simulated Sentinel-2 MSI TOA BRF over FUR006 using the forest mesh reconstructed from automated tree segmentation closely matches the same simulation using the forest mesh from manual tree segmentation (Fig.~\ref{fig:manvsauto}). The mean relative difference over the four pixels is less than 1 \% for all spectral bands, with the maximum pixel difference less than 3 \%. The magnitude of the relative difference seems to be inversely related to the magnitude of the BRF, i.e. bands with a higher BRF have a slightly smaller relative difference. The largest individual and mean difference appears at B11 and B12. There is no relevant bias in the mean BRF over the four pixels between the automated and manual reconstruction (-0.0003).

\begin{figure}[htb!]
	\centering
	\includegraphics[width=\textwidth]{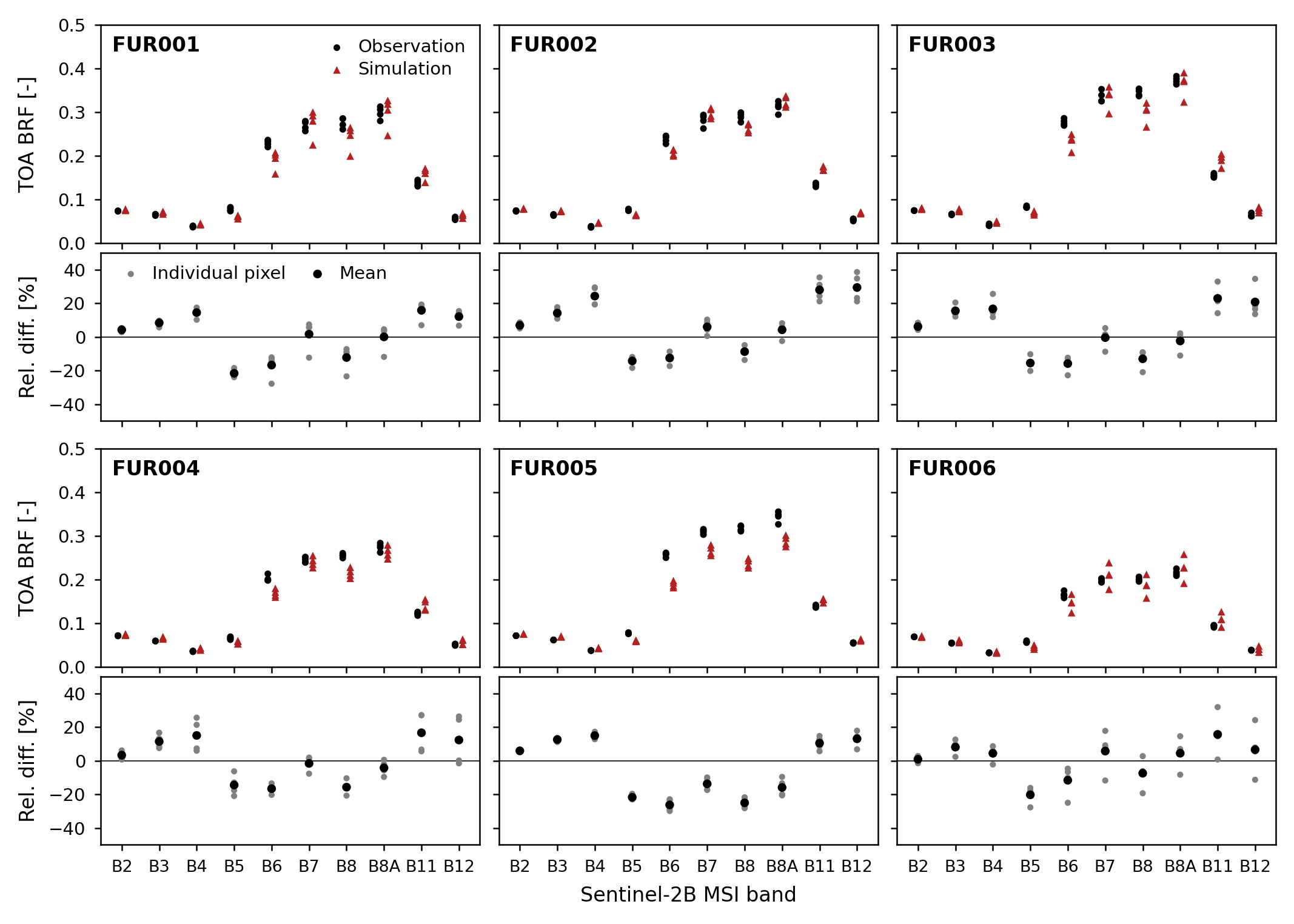}
	\caption{Comparison between the simulated and observed Sentinel 2B MSI top of atmosphere (TOA) bidirectional reflectance factor (BRF) for the six Furioso plots. Data points represent four 20$\times$20 m pixels centered on the plots. The relative difference is calculated as \emph{(simulated -- observed) / observed}.}
	\label{fig:simvsreal}
\end{figure}

Using the near-automated reconstructions of all six Furioso plots, Fig.~\ref{fig:simvsreal} compares the simulated versus the observed Sentinel 2 MSI TOA BRF. Overall, the simulations match the observed pattern and capture the inter-plot variation. However, the discrepancy remains considerable with relative BRF differences up to 30 \%. For all plots, the BRF is overestimated for B2, B3, B4, B11, B12 and underestimated for bands B5, B6, B8. The discrepancy between observation and simulation is the lowest for B2, B7 and B8a.

\subsection{Synthetic data generation}

The results of the simulated laser scanning and satellite optical imaging demonstrate the potential of our near-automated virtual forest reconstruction workflow combined with RT modelling. As simulations sufficiently approach reality, this framework can be used to generate diverse synthetic scenarios for virtually any sensor while having access to the known ground truth.

\begin{figure}[htb!]
	\centering
	\includegraphics[width=\textwidth]{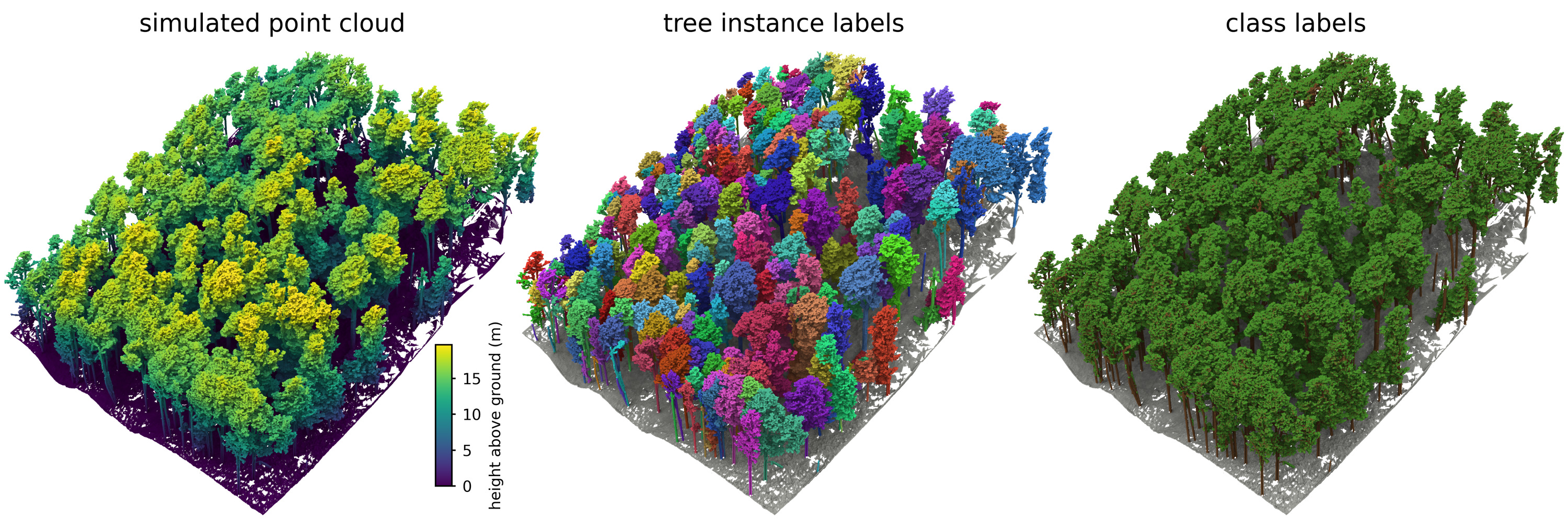}
	\caption{Simulated TLS point cloud given the forest mesh reconstruction of FUR006 with corresponding tree instance label (unique color per tree) and semantic class labels (green = leaf, brown = wood, grey = terrain).}
	\label{fig:synthtls}
\end{figure}

To illustrate this, Fig.~\ref{fig:synthtls} shows a simulated forest plot point cloud with corresponding known tree instance and semantic class labels. The point cloud was derived by merging multiple simulated scans within the virtual forest (36 upright scans in a 6$\times$6 grid with 10 m spacing and scanner origin 1.7 m above the terrain mesh) and subsequently downsampling the complete point cloud to 1 cm voxel resolution, similar to a standard \emph{real} workflow. As the object on which a pulse reflects is exactly known within the simulation environment, the true instance and semantic label for each point is known.

\begin{figure}[htb!]
	\centering
	\includegraphics[width=\textwidth]{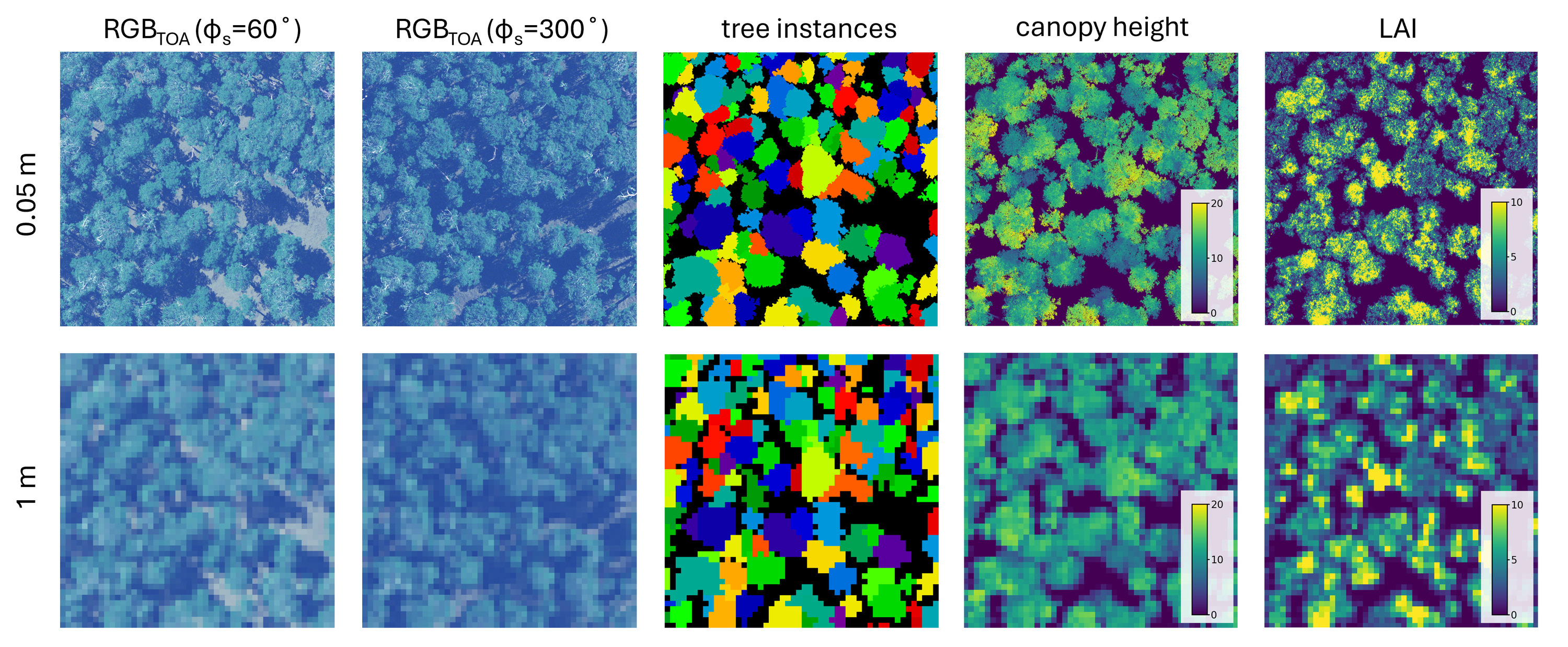}
	\caption{High spatial resolution simulations over the FUR006 virtual forest scene (50$\times$50 m) showing TOA RGB (440 nm, 550 nm, 660 nm) BRF images at two different solar azimuth angles ($\varphi$\textsubscript{s}) (sun zenith = 30$^{\circ}$, sensor zenith = 0$^{\circ}$), with examples of corresponding ground truth labels (unique tree instance delineations, canopy height [m] and leaf area index [m\textsuperscript{2}/m\textsuperscript{2}]) derived from the forest mesh reconstruction.}
	\label{fig:synthimg}
\end{figure}

Similarly, Fig.~\ref{fig:synthimg} shows an example of simulated high resolution RGB satellite images of a virtual forest scene with corresponding known labels. The RT simulation framework allows the use of the same scene to generate, for example, images under multiple illumination conditions and spatial resolutions while maintaining the same labels. The labels can be both categorical or continuous and are derived from the forest triangular mesh by applying geometrical projections or directional intersection sampling. Fig.~\ref{fig:synthimg} shows only a few potential labels, but more properties can be derived from either the structural or spectral input, such as canopy cover, tree species, dead trees, leaf pigment content or biomass.

\section{Discussion}

\subsection{Methodological strengths}

Our proposed methodology allows for low effort near-automated virtual forest reconstruction using state-of-the-art open-source tools. RayExtract is computationally efficient, easy to use, and integrates individual tree segmentation, leaf-wood segmentation and QSM fitting. It allows flexible QSM fitting, yet its algorithmic heuristics guide and constrain the fitting to represent realistic tree morphology, important for the sparser point cloud sampling density in the top of the canopy. LeafGen guarantees statistical fidelity through matching flexibly specified leaf distributions and numerical correctness through avoiding leaf intersections, making it well suited for RT simulation. Helios++ and Eradiate are advanced, actively developed and maintained RT models, providing a broad suite of simulation opportunities. This advancement in automation, efficiency and flexibility enables the viable reconstruction of virtual forest replicas from a myriad of TLS forest point clouds. Promisingly, our results show that in the context of 3D RT modelling, automated methods have the potential to substitute manual tree point cloud segmentation -- arguably the primary processing bottleneck -- with limited effects on plant area density distribution (Fig.~\ref{fig:profiles}) and RT simulations (e.g. \textless{} 1 \% on the S2 TOA BRF, Fig.~\ref{fig:manvsauto}). Moreover, the proposed framework provides a powerful instrument for forest RT simulation, having applications in sensitivity analysis, sensor calibration/validation and design, and algorithm development and testing.

A major benefit of the framework is that compared to real-world forest environments a virtual environment facilitates testing of various configurations. This enables the study of the influence of changing structural, spectral, atmospheric, topographic or sun-sensor geometric variables and analyzing their associated sensitivity and uncertainty on a target radiative quantity \citep{verrelst2019global}. The result of such analyses can provide information on the importance of the latter variables and focus future efforts towards the ones requiring more attention. For example, varying known leaf parameters and distributions with LeafGen allows us to study their effect on sensor acquisitions such as lidar point clouds or satellite multi-/hyperspectral images. Additionally, the virtual forest simulation framework can aid in disentangling which forest information can actually be retrieved with which sensor and at which spatial and spectral resolution. In this sense, it can also support future sensor design.

In case of satellite simulation, Eradiate's advanced atmospheric RT coupling permits sensitivity analysis on TOA products, thereby bypassing any additional uncertainty introduced by atmospheric correction algorithms when comparing with real observations. Of course, comparing real observations to simulations (Fig.~\ref{fig:simvsreal}) remains challenging due to geolocation errors (particularly in regions with strong topography); wind effects not being modelled in the `stationary' virtual forest \citep{zhang2025}; the absence of 3D cloud effects; simplifications and assumptions in scene geometry, spectral characterization and RT simulations (see section~\ref{sec:limitations}); and associated uncertainties on both the observation and simulation \citep{verrelst2026}.

Having access to the exact true values of the virtual forest offers full experimental control. Particularly compared to a voxel-based representation, a mesh-based representation guarantees unambiguous structural ground truth. For the case of virtual laser scanning, this can, for instance, be valuable to empirically test methods such as occlusion mapping or canopy property estimators (e.g. for plant area or angle distributions), which are otherwise analytically intractable and near-impossible to validate on real world datasets. Moreover, large synthetic labeled datasets including various platforms (terrestrial, mobile, airborne, etc.), scanner types and scanning configurations (angular resolution, scanning pattern, etc.) can be generated to (pre-)train generic learning-based forest point cloud segmentation models (Fig.~\ref{fig:synthtls}). Similarly, synthetic labeled datasets can be generated for high spatial resolution airborne or spaceborne optical imaging sensors to train instance or semantic algorithms for the mapping of, for example, dead or defoliated trees (by simulating trees with and without leaves), individual tree crowns, species mapping, or any other biophysical variable that can be retrieved from the virtual forest (Fig.~\ref{fig:synthimg}). On a temporal level, if phenological or disturbance information is available, multi-temporal datasets can be generated for change detection \citep{calders2025}. Finally, the framework is arguably highly suitable to generate data to train geospatial foundation models similar to AlphaEarth or TESSERA to provide robust embeddings based on (dis-)similarity between scene variables \citep{brown2025, feng2026}.

\subsection{Limitations and challenges} \label{sec:limitations}

\subsubsection{Virtual forest reconstruction}

A number of factors affect virtual forest reconstruction realism. A first factor is the point cloud quality. Lidar derived point clouds only represent a discrete directional sampling of surfaces in 3D space and are, especially in a forest setting, inherently incomplete and noisy due to, among others, occlusion, wind, scanner beam divergence and co-registration errors. Particularly in dense and taller forests, TLS has its limits in sampling the upper canopy, hence limiting reliable surface reconstruction. Because of incomplete and uneven sampling, reconstruction assumptions and approximations are inevitable.

Accurate leaf generation remains challenging, primarily due to the difficulty in reliably estimating leaf distributions from field, TLS or other remote sensing measurements. Additionally, the automated detection of leafless trees and branches is non-trivial. The approach incorporated into our workflow using thresholds of point cloud density around cylinders proved to be rather ineffective, mainly due to imperfect cylinder fitting and the substantial presence of lichen covering the lenga trees, making dead trees or branches look foliated purely based on the point cloud.

Furthermore, our workflow does not consider the reconstruction of non-tree elements such as understory, fallen deadwood, rocks, lianas and elements covering tree stems (moss, lichen, epiphytes, etc.), which may have a significant impact on RT simulation \citep{lin2025}. A number of geometric simplifications are also made: leaves and woody surfaces do not have fine scale structure or texture, and there is no distinction between the adaxial and abaxial side of leaves. Additionally, combining the TLS derived terrain mesh with the background DEM mesh without stitching artifacts is a non-trivial problem. In this study we have partly ignored this problem and did not examine the effect of the minor gap between the terrain and DEM mesh which deserves future attention.

A last important consideration is that the lenga forest considered in this study is mono-species. Hence, although errors in the automated forest point cloud segmentation lead to errors in the individual tree morphologies, the plot-level 3D distribution of species-specific surface material is less affected. For forests with multiple tree species, however, erroneous tree segmentation will lead to an altered distribution of species traits such as the spectral and leaf properties. An additional species identification step in the workflow is therefore required. While RayExtract is currently state-of-the-art for tree instance segmentation, it can be substituted with future better methods, especially if methods become available capable of combining tree segmentation with species classification.

\subsubsection{Radiative transfer simulation}

For virtual laser scanning, the main observed limitation is the apparent absence of noise patterns in the simulated point cloud which are present in the real point cloud. This may be attributed to factors such as instrument noise or the absence of fine-scale detail in the scene geometry. While noise can be added in the Helios++ simulation, one of the main challenges remains to be the difficulty of direct comparison between real and simulated point clouds. One potential approach may be to use derived quantitative metrics such as gap fraction profiles or ray path length distributions.

For the satellite optical imaging simulation using Eradiate, we can distinguish between simplifications made within this study and actual limitations of the system. For the former, atmosphere simplifications include the use of a standard thermophysical profile, the rescaling of molar fractions for only a limited number of molecular components, and the use of a constant aerosol layer. Scene simplifications include using a plane parallel instead of a spherical shell geometry (i.e. flat earth), using a relatively small 3D buffer (15 m), using a single average reflectance/transmittance spectrum for all elements within a scene component (leaf, wood, understory, background DEM), using spectra collected at a different time and under different weather conditions than the satellite overpass, and assuming a Lambertian BRDF for all elements. Illumination and sensor geometry simplifications include using average acquisition solar and viewing angles, which may deviate up to 2$^{\circ}$ from the actual angles due to plot location and detector differences.

If more scene data and computing power is available, however, all of the abovementioned simplifications can be made more complex. In contrast, some limitations are inherent to the RT model. For example, Eradiate is constrained to a 1D atmospheric representation, assumes steady state of the scene and light transport (i.e. non transient rendering), and simulations include sampling noise characteristic of Monte Carlo ray-tracing methods. Ultimately, RT models remain an approximation of reality and digitizing the complete dynamic radiative earth system at fine scale may be arguably impossible, nonetheless, sufficiently possible to be useful.

\subsection{Future work}

Future work can focus on a number of different aspects. First, our workflow can be applied and extended to build virtual forest replicas for a range of forest ecosystems. Automating the reconstruction of forest with multiple tree species and needle trees will require particular attention \citep{janoutova2019, hanousek2026}. The resulting virtual forest library would facilitate cross-ecosystem sensor cal/val activities, structural and spectral parameter sensitivity analysis, and novel retrieval algorithm development.

Second, streamlining the proposed tools and workflow would enable a broader adoption within the community. For example, LeafGen could be incorporated into RayCloudTools, or lidar simulation into Eradiate. Additionally, expanding simulations to the thermal and microwave domain at the same level of detail found for the optical domain presents challenging but exciting research avenues.

Lastly, virtual forest reconstruction can be scaled to larger areas. This can include testing the applicability of our workflow to drone lidar, or using synthetic forest generation based on a TLS tree library, optionally combined with larger scale forest structural statistics and canopy cover or height maps. Here, an ancillary challenge will be the computational constraints, making RT model efficiency key.

\section{Conclusion}

We presented a near-automated workflow for reconstructing explicit, mesh-based virtual forest replicas from TLS point clouds using open-source tools, combining RayExtract for terrain extraction, tree instance segmentation, and QSM fitting with LeafGen for foliage generation. The workflow was demonstrated by reconstructing detailed virtual scenes for six lenga beech forest plots in Patagonia National Park, Chile.

Our comparison between manual and automated tree segmentation for one of the plots showed that automated reconstruction preserved the main structural properties relevant to RT simulation. WAD and LAD vertical profiles were highly similar (10.1 \% and 11.8 \% relative mean absolute differences), and canopy cover differed only marginally between manual and automated reconstructions ($\sim$1 \%). This similarity was also reflected in downstream simulations: Sentinel-2 MSI TOA BRF differed by less than 1\% on average across spectral bands, and virtual TLS scans reproduced the spatial patterns of real TLS observations. These results indicate that automated tree instance segmentation can replace manual segmentation for many RT-oriented applications, substantially reducing one of the major bottlenecks in virtual forest reconstruction.

The comparison with real observations further demonstrated both the potential and current limitations of the approach. Simulated TLS scans visually matched the real scans but lacked some fine-scale noise and structural complexity such as understory present in the measured point clouds. Sentinel-2 simulations captured the overall spectral and inter-plot patterns, but relative discrepancies of up to $\sim$30\% remained. These differences likely arise from combined uncertainties in scene reconstruction, spectral parameterization, atmospheric representation, geolocation, topography, wind effects, and simplifying assumptions in the RT setup. Future work should therefore focus on quantitative TLS comparison metrics, improved leaf and understory reconstruction, more detailed spectral and BRDF characterization, sensitivity analysis, and extension to more structurally and compositionally diverse forest ecosystems.

Beyond validation, the workflow demonstrates the value of explicit 3D virtual forests as controlled experimental environments. Because the geometry, material properties, and labels of the virtual scene are known, the same forest can be simulated under different sensor, illumination, viewing, atmospheric, structural, or spectral conditions while retaining exact ground truth. This enables the generation of labelled synthetic remote sensing data for method testing, sensor design, uncertainty analysis, and the training of machine-learning models for forest mapping. By making virtual forest reconstruction from TLS more scalable and reproducible, the proposed framework supports the development of physics-based remote sensing methods and contributes to transparent and responsible forest information production.

\section*{CRediT authorship contribution statement}

\textbf{Wouter A. J. Van den Broeck}: Writing -- original draft, Visualization, Validation, Software, Methodology, Investigation, Formal analysis, Data curation, Conceptualization. \textbf{Jennifer S. Adams:} Writing -- review \& editing, Supervision, Conceptualization. \textbf{Gabriel Castro:} Writing -- review \& editing, Data curation, Conceptualization. \textbf{Roberto O. Chávez}: Writing -- review \& editing, Resources, Project administration, Funding acquisition, Data curation, Conceptualization. \textbf{Wout Cherlet:} Writing -- review \& editing, Software, Conceptualization. \textbf{Zane T. Cooper:} Writing -- review \& editing, Software, Data curation, Conceptualization. \textbf{Ignacio Lopez}: Writing -- review \& editing, Data Curation, Conceptualization. \textbf{Pietari Mönkkönen}: Writing -- review \& editing, Software, Conceptualization. \textbf{Niall Origo}: Writing -- review \& editing, Supervision, Conceptualization. \textbf{Kim Calders:} Writing -- review \& editing, Supervision, Resources, Project administration, Funding acquisition, Data curation.

\section*{Data and code availability statement}

Code will be made available.

Mesh models and spectra: \url{https://zenodo.org/records/23653380}.

Point clouds: \url{https://3dtrees.earth/collections/229}.

\section*{Declaration of competing interest}

The authors declare that they have no known competing financial interests or personal relationships that could have appeared to influence the work reported in this paper.

\section*{Acknowledgements}

WVDB, WC, ZC, NO and KC were funded by the European Union (ERC-2021-STG Grant agreement No. 101039795). Views and opinions expressed are however those of the author(s) only and do not necessarily reflect those of the European Union or the European Research Council Executive Agency. Neither the European Union nor the granting authority can be held responsible for them. JSA was supported by the ESA PRODEX Trishna T-SEC project (PEA C4000133711). PM was supported by the Research Council of Finland (grant 369241). RC was supported by FONDECYT Regular 1211924 and ANID Financiamiento Basal IEB-FB210006.

\section*{Declaration of generative AI and AI-assisted technologies in the manuscript preparation process}

During the preparation of this work the author(s) minorly used OpenAI GPT 5.5 for proofreading of the manuscript. After using this tool/service, the author(s) reviewed and edited the content as needed and take(s) full responsibility for the content of the published article.

\bibliographystyle{elsarticle-harv}
\bibliography{references}

\clearpage
\appendix

\makeatletter
\renewcommand{\@seccntformat}[1]{Appendix \csname the#1\endcsname:\ }
\@addtoreset{figure}{section}
\@addtoreset{equation}{section}
\makeatother
\renewcommand{\thefigure}{\thesection.\arabic{figure}}
\renewcommand{\theequation}{\thesection.\arabic{equation}}
\renewcommand{\theHfigure}{appendix.\thesection.\arabic{figure}}
\renewcommand{\theHequation}{appendix.\thesection.\arabic{equation}}

\section{additional figures}

\begin{figure}[H]
	\centering
	\includegraphics[width=0.88\textwidth]{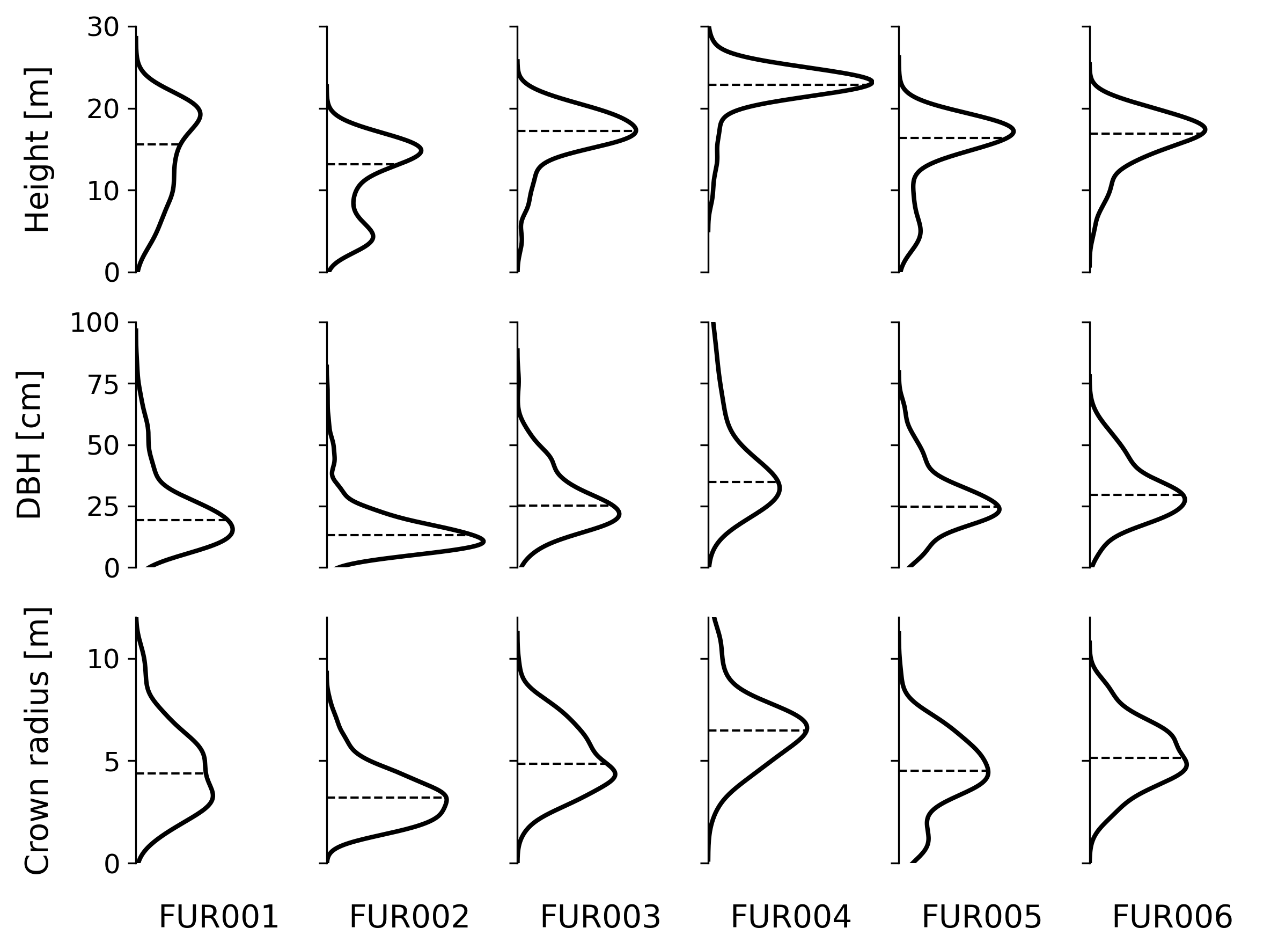}
	\caption{Kernel density estimates with indication of the median value (dashed line) for tree height, diameter at breast height (DBH) and crown radius for the six forest plots. Individual tree statistics were derived using RayExtract applied to the 50$\times$50m forest plot point clouds, including only living trees (based on visual assessment) with DBH threshold \textgreater{} 2 cm.}
	\label{fig:distributions}
\end{figure}

\begin{figure}[H]
	\centering
	\includegraphics[width=0.75\textwidth]{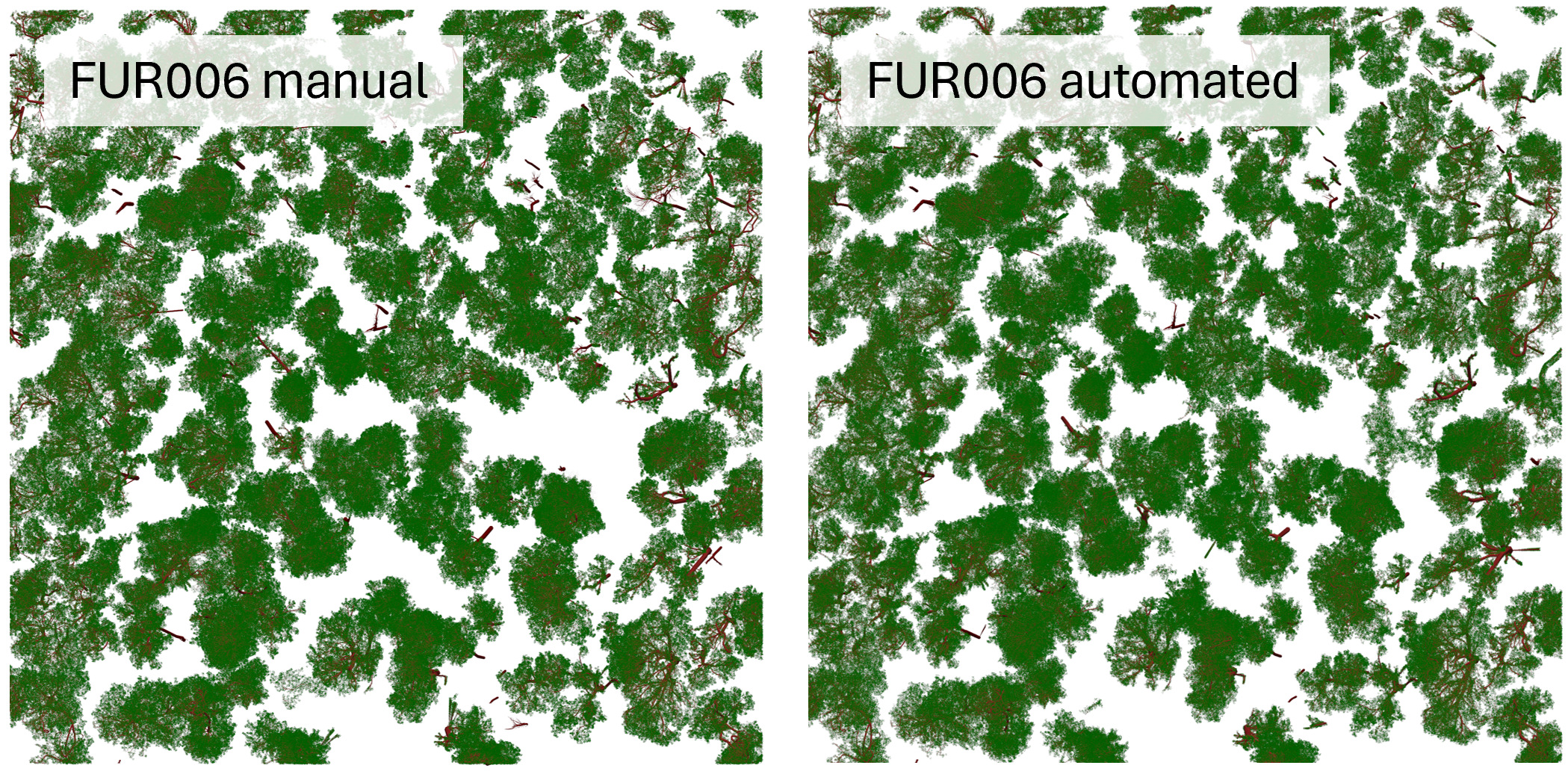}
	\caption{Top view of the mesh reconstruction for the 70$\times$70 m FUR006 plot using manual tree segmentation or automated tree segmentation using RayExtract. Brown = wood meshes, green = leaf meshes (terrain mesh not shown).}
	\label{fig:topmanauto}
\end{figure}

\begin{figure}[H]
	\centering
	\includegraphics[width=\textwidth]{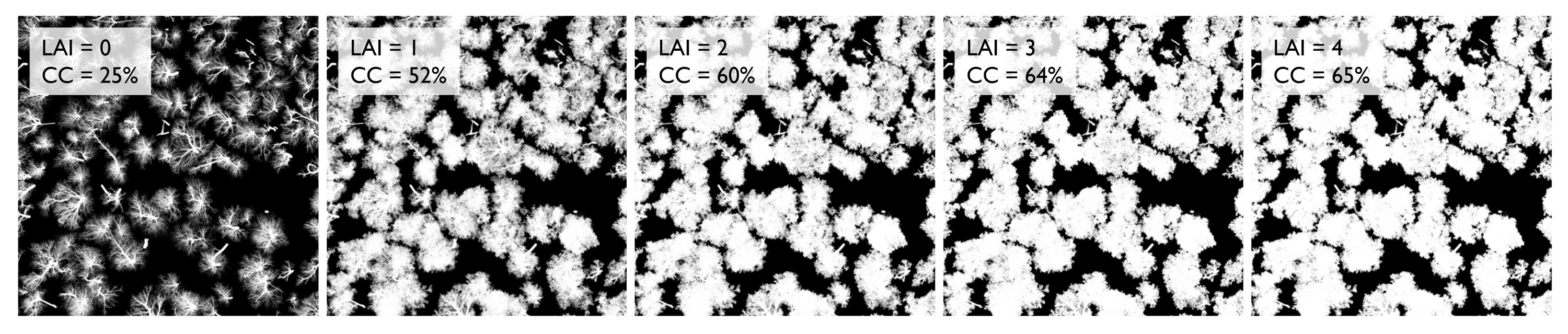}
	\caption{Orthographic top view of the triangular mesh reconstruction of stems and leaves of FUR006, with varying leaf area index (LAI [m\textsuperscript{2}/m\textsuperscript{2}]) and corresponding canopy cover (CC).}
	\label{fig:lai}
\end{figure}

\begin{figure}[H]
	\centering
	\includegraphics[width=0.60\textwidth]{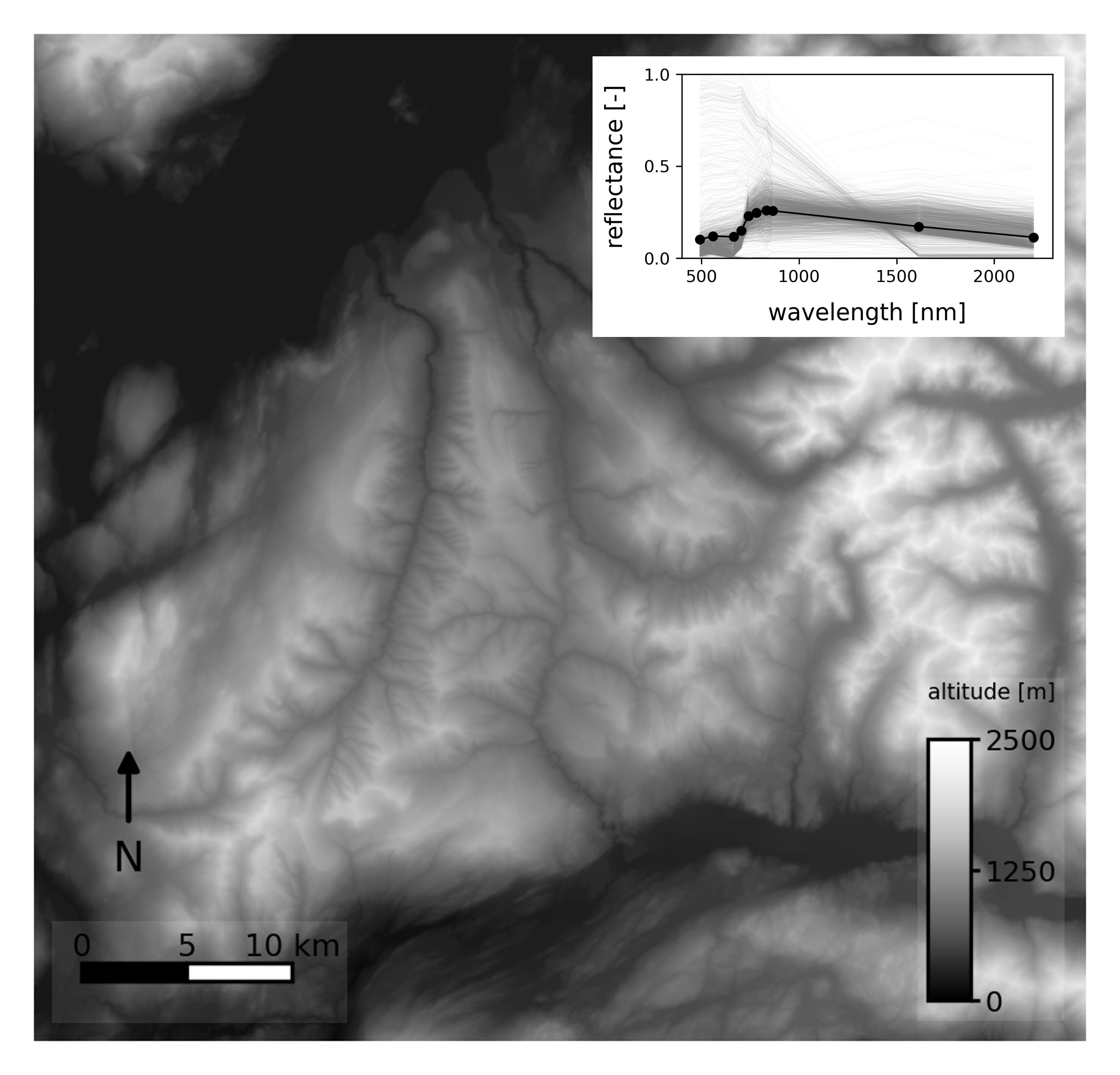}
	\caption{Copernicus digital elevation model (60$\times$60 km, 30 m GSD) centered on the Furioso valley. The inset shows the average Sentinel 2 L2a surface reflectance over the same area from a cloud free composite from January 2025, interpolated on the band central wavelengths.}
	\label{fig:dem}
\end{figure}

\begin{figure}[H]
	\centering
	\includegraphics[width=\textwidth]{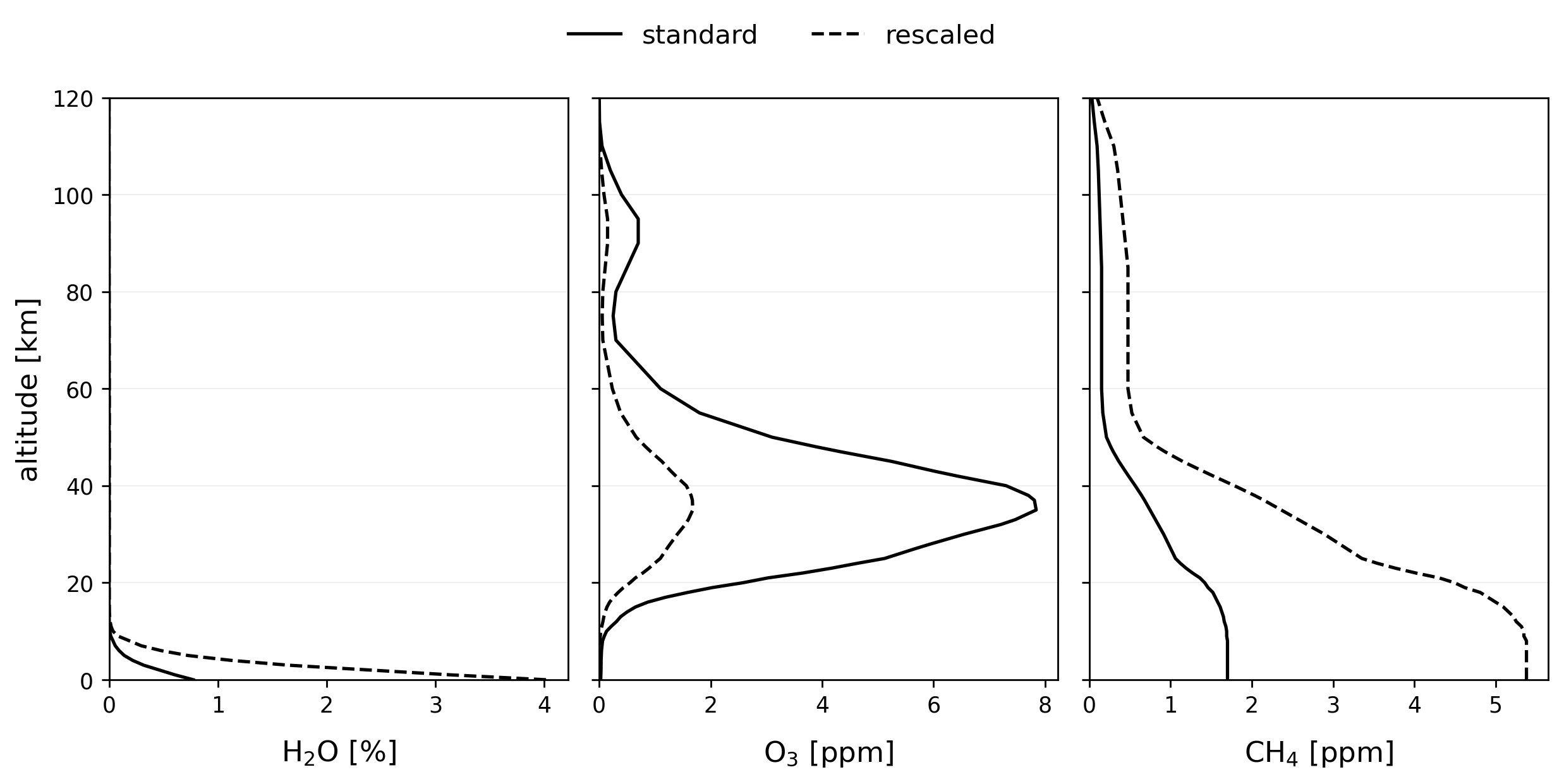}
	\caption{Afgl 1986 US standard atmospheric profiles for water vapour, ozone and methane, rescaled according to the total column values retrieved from the Copernicus Atmospheric Monitoring Service.}
	\label{fig:atmosphere}
\end{figure}

\section{atmospheric scaling factor calculation} \label{app:scaling}

Conversion of total column mass to mol fraction:

\begin{equation} \label{eq:ntc}
	n_{tc} = \frac{m_{tc}}{M}
\end{equation}

\begin{equation} \label{eq:nair}
	n_{\mathit{tc\ air}} = \frac{p_{\mathit{surface}}}{g \cdot M_{\mathit{air}}}
\end{equation}

\begin{equation} \label{eq:nfrac}
	n_{\mathit{fraction}} = n_{tc}/n_{\mathit{tc\ air}}
\end{equation}

With $n_{tc}$ [mol/m\textsuperscript{2}] the total column mol, $m_{tc}$ [kg/m\textsuperscript{2}] the total column mass of an atmospheric component, $M$ [kg/mol] the molar mass, $p_{\mathit{surface}}$ [pa] the surface pressure, $g$ the earth's gravitational acceleration (9.80665 m/s\textsuperscript{2}), and $M_{\mathit{air}}$ the molar mass of dry air (0.0289644 kg/mol).

\end{document}